\documentclass[11pt,letterpaper]{article}

\usepackage[margin=1in]{geometry}
\usepackage[T1]{fontenc}
\usepackage{newtxtext}
\usepackage{helvet}
\usepackage{courier}
\usepackage[hyphens]{url}
\usepackage{natbib}
\usepackage{caption}
\usepackage[hypertexnames=false]{hyperref}
\usepackage{amsmath,amsfonts,amssymb,amsthm}
\usepackage{thmtools}
\makeatletter\IfFormatAtLeastTF{2026-06-01}{\let\thmt@autorefsetup\relax}{}\makeatother
\usepackage{graphicx}
\usepackage{booktabs}
\usepackage{array}
\usepackage{multirow}
\usepackage{placeins}
\usepackage{pdflscape}
\usepackage{tikz}
\usepackage{xcolor}
\usepackage[noabbrev]{cleveref}

\usepackage{amsmath,amsfonts,bm}

\def\eqref#1{equation~\ref{#1}}

\def\1{\bm{1}}

\DeclareMathAlphabet{\mathsfit}{\encodingdefault}{\sfdefault}{m}{sl}
\SetMathAlphabet{\mathsfit}{bold}{\encodingdefault}{\sfdefault}{bx}{n}

\newtheorem{theorem}{Theorem}

\newtheorem{corollary}[theorem]{Corollary}
\crefname{section}{section}{sections}
\Crefname{section}{Section}{Sections}
\crefname{subsection}{section}{sections}
\Crefname{subsection}{Section}{Sections}
\crefname{subsubsection}{section}{sections}
\Crefname{subsubsection}{Section}{Sections}
\crefname{figure}{Figure}{figures}
\Crefname{figure}{Figure}{Figures}
\crefname{table}{Table}{tables}
\Crefname{table}{Table}{Tables}
\crefname{equation}{equation}{equations}
\Crefname{equation}{Equation}{Equations}
\crefname{theorem}{theorem}{theorems}
\Crefname{theorem}{Theorem}{Theorems}
\crefname{lemma}{lemma}{lemmas}
\Crefname{lemma}{Lemma}{Lemmas}
\crefname{proposition}{proposition}{propositions}
\Crefname{proposition}{Proposition}{Propositions}
\crefname{corollary}{corollary}{corollaries}
\Crefname{corollary}{Corollary}{Corollaries}
\crefname{appendix}{appendix}{appendices}
\Crefname{appendix}{Appendix}{Appendices}
\crefname{appendixfigure}{appendix figure}{appendix figures}
\Crefname{appendixfigure}{Appendix figure}{Appendix figures}
\crefname{appendixtable}{appendix table}{appendix tables}
\Crefname{appendixtable}{Appendix table}{Appendix tables}

\newcommand{\citeposs}[1]{\citeauthor{#1}'s (\citeyear{#1})}

\title{SigMI: Sigmoid Contrastive Models \\
Estimate Pointwise Mutual Information}

\author{
  Nicolas Stellwag$^{1,2}$, Caterina Galat\`a$^{1}$, Romain Valabregue$^{1}$,\\
  William M.~Wells III$^{2,3}$, Nazim Haouchine$^{2}$, Reuben Dorent$^{1}$\\[6pt]
  \parbox{0.85\textwidth}{\centering\small
  $^{1}$Sorbonne Universit\'e, Institut du Cerveau - Paris Brain Institute - ICM, CNRS, Inria, Inserm, AP-HP, H\^opital de la Piti\'e Salp\^etri\`ere, 75013 Paris, France\\
  $^{2}$Harvard Medical School, Brigham and Women's Hospital, Boston, MA, USA\\
  $^{3}$Massachusetts Institute of Technology, Cambridge, MA, USA\\[4pt]
  \texttt{reuben.dorent@inria.fr}}
}
\date{}

\begin{document}

\maketitle

\begin{abstract}
Histogram-based approximations of mutual information (MI) have long been used as multimodal similarity measures for medical image registration. Representation learning emerged as an alternative approach, but its connection to mutual information is lost when applied to image registration. We connect both lines of work by making explicit that sigmoid contrastive models like SigLIP estimate pointwise mutual information (PMI): trained to distinguish samples from a joint distribution from deranged pairs approximating the product of its marginals, their optimal logits recover PMI up to a correction for the sampling class prior. These \emph{sigmoidal mutual information estimators} (\mbox{SigMIs}) can estimate calibrated PMI, independent of the training prior. Their estimation error can be described in terms of excess classification risk, and they provide information-theoretic interpretations of SigLIP's temperature and bias parameters. Applying our findings to medical image registration, we propose fully convolutional \mbox{SigMIs} that learn dense image representations whose dot products estimate local PMI. We train our models on domain-randomized synthetic images from just five brain segmentation maps. Across three registration algorithms and four datasets, two \mbox{SigMI} variants each win in 6 of 12 settings, together in 8. Our code and weights are available \href{https://github.com/aramis-lab/SigMI}{here}.
\end{abstract}

\section{Introduction}

Multimodal image registration requires a measure of whether two observations are spatially aligned. For three decades, the criterion of choice has been mutual information (MI)~\citep{viola1997alignment, maes1997mi}, which makes no
assumption of a functional relation between intensities. MI is the expectation under the joint distribution of the \emph{pointwise} mutual information (PMI),
\begin{equation}
    I[U;V] = \mathbb{E}_{(u,v)\sim p_{UV}}\!\left[\mathrm{PMI}(u,v)\right],
    \qquad
    \mathrm{PMI}(u,v) = \log \frac{p_{UV}(u,v)}{p_U(u)\,p_V(v)},
    \label{eq:mi_as_expected_pmi}
\end{equation}
and a registration solver typically requires this pointwise term at every location rather than the global MI estimate to handle a spatially varying joint distribution. Localized MI estimators do provide this pointwise MI but under an additional assumption. Histogram-based MI estimators~\citep{klein2008localizedmi, loeckx2010cmi, rivaz2014ccmi} spread a fixed number of samples over an increasing number of bins as spatial degrees of freedom are added, trading bias for variance. Regional MI~\citep{russakoff2004regionalmi} avoids binning by estimating the entropies of neighborhood vectors under a Gaussian approximation, at the cost of the distribution-free property that initially motivates the use of MI. Neural estimators leverage a trained network instead of histograms but remain global and must be refitted for each image pair~\citep{nan2020drmime, snaauw2022mine}.

A second line of MI-based registration methods learns modality-invariant descriptors and uses their similarity as the registration criterion~\citep{pielawski2020comir, dey2025anatomix}. Both use InfoNCE-like objectives, whose standard form lower bounds MI~\citep{oord2019infonce}. Evaluating that
bound requires normalizing the score of a pair against others in its batch, and its value is upper-bounded by $\log B$, where $B$ is the batch size~\citep{poole2019bounds}. At registration time, however, pairs are scored without a batch, i.e., one at a time. The bound thus plays no role in the registration criterion itself.
Outside registration, a popular alternative to InfoNCE is SigLIP~\citep{zhai2023siglip}. By applying an independent binary decision to each score, i.e. without normalizing over the batch, the sigmoid loss allows scaling up the batch size, while also performing better at smaller batch sizes. However, this strategy is usually interpreted as trading the information-theoretic interpretation for scalability.

In this work, we make explicit that the sigmoid objective retains an information-theoretic interpretation: an encoder trained with the SigLIP objective is already a PMI estimator and can be leveraged for image registration. Subtracting the log odds of the implied class prior $\pi = 1/B$ from that score yields an estimate of PMI under no assumption of class balance~\citep{gutmann2012noise, levy2014neural, liao2020demi, tsai2020pointwise}. This positions SigLIP in the two-step family of MI estimators, in which the MI estimate is obtained from the trained discriminator rather than from the value of its objective~\citep{liao2020demi, letizia2024fdime}. Since that score is affine in the cosine similarity between unit embeddings $\varphi_\theta$, with temperature $t$ and bias $b$,
\begin{equation}
    \widehat{\mathrm{PMI}}(u,v)
    = t\,\bigl\langle \varphi_\theta(u), \varphi_\theta(v) \bigr\rangle + \tilde{b},
    \qquad
    \tilde{b} = b - \log\frac{\pi}{1-\pi},
    \label{eq:pmi_dot_intro}
\end{equation}
both coefficients can be interpreted: $2t$ bounds the range of the estimator in nats, and $\tilde b$ is its center.

\paragraph{Contributions.}
We (i) make explicit that the SigLIP objective is a two-step MI estimator that
recovers pointwise MI under \emph{any} class prior; (ii) give its closed form  and a bound on its pointwise error; (iii) instantiate it for multimodal medical image registration as a fully 3D convolutional encoder that outputs a dense, solver-agnostic PMI estimator, trained only on domain-randomized synthesis from five anatomical templates and no real images; and (iv) evaluate it exhaustively across four datasets and three solver classes, including MRI, CT and ultrasound modalities and brain and abdominal anatomy, showing that a SigMI variant outperforms all handcrafted and learned measures in 8 of 12 settings (R9 and R17 alone: 6 each). Plugged into existing solvers, our method is also competitive with end-to-end methods that design solver and measure together.

\begin{figure}[t!]
    \centering
    \includegraphics[width=1\linewidth]{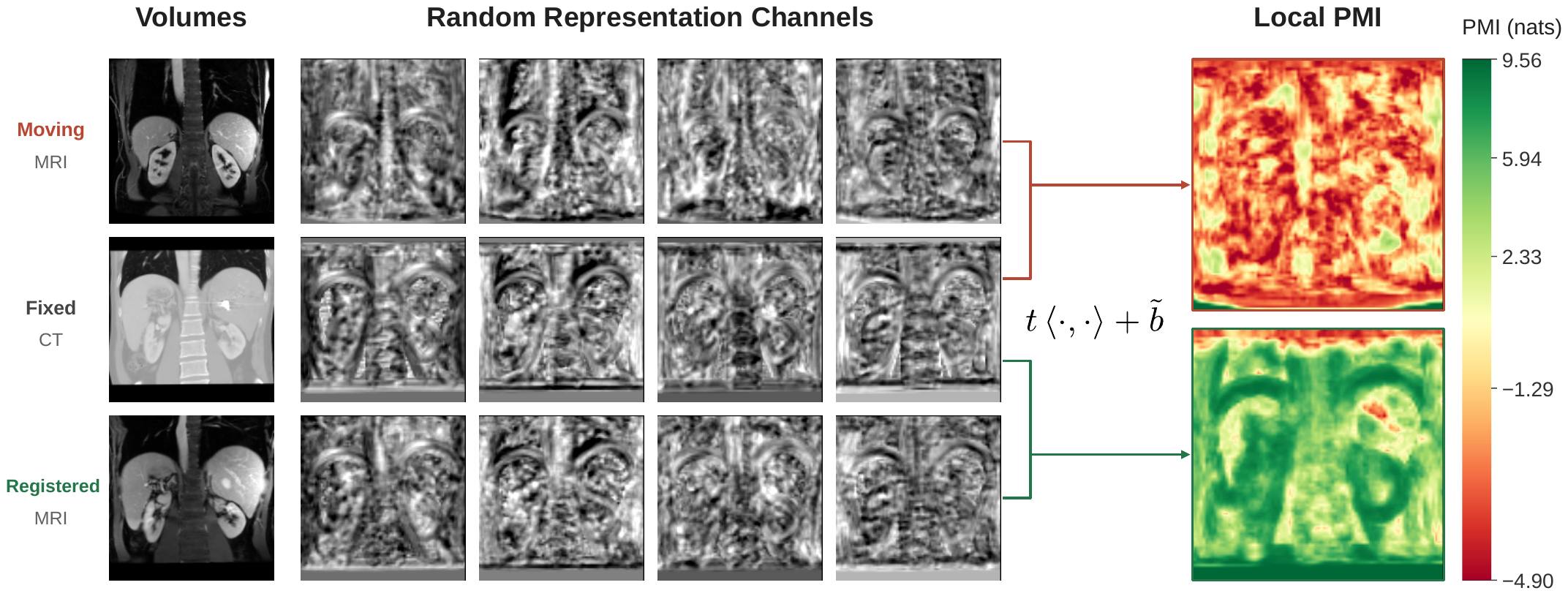}

    \caption{\textbf{Estimator for medical images.} Our method extracts dense
    embeddings for both images. Each embedding depends on a cubic local image
    window centered on it. All local PMI estimates are computed with
    element-wise dot products of the two embedding fields.}
    \label{fig:four_panel}
\end{figure}

\section{Related work}
\label{sec:related}
\noindent\textbf{Handcrafted similarity measures.}
Alternatives to MI~\citep{viola1997alignment, maes1997mi} trade its generality for an assumption on the intensity relation. The correlation ratio~\citep{roche1998cr} and its local variants~\citep{gong2019swrcr, honkamaa2025locor} assume that one intensity is a function of the other, globally or within a window. LC$^2$~\citep{wein2013lc2} models this relation locally as a linear combination of the other intensity and its gradient magnitude. MIND-SSC~\citep{heinrich2012mind, heinrich2013ssc} assumes that local self-similarity is shared across modalities.

\noindent\textbf{Learned similarity measures and representations.}
Learned measures relax these assumptions, but their values have no information-theoretic interpretation, as their scale is set by a teacher metric or a training loss. Most of them are also trained for specific modalities, and none is evaluated on a modality pair unseen during training: \citet{simonovsky2016deepmetric} classify aligned versus misaligned patches from registered T1-T2 pairs, CoMIR~\citep{pielawski2020comir} trains one network per modality on aligned images, and ContraReg~\citep{dey2022contrareg} and \citet{mok2024masir} are trained on images of the modalities they register. DISA~\citep{ronchetti2023disa} is trained once, on a specific modality pair, and transfers to unseen anatomies and modality pairs, but its feature dot product aims to approximate LC$^2$ and therefore keeps its local linear model. Closest to our setting, Anatomix~\citep{dey2025anatomix} is also trained contrastively on domain-randomized synthetic volumes, but its positives are all voxels sharing a synthetic label~\citep{khosla2020supervised} and not corresponding voxels. Their features thus tend to be homogeneous within regions and well-suited for segmentation tasks. However, their best registration performance relies on the concatenation of their features with MIND-SSC.

\noindent\textbf{Neural estimation of mutual information.}
Variational MI estimators~\citep{belghazi2018mine, poole2019bounds} optimize a lower bound whose variance can grow exponentially with the true MI~\citep{song2020limitations}. They have been used for image registration to estimate a global MI value per image pair~\citep{nan2020drmime, snaauw2022mine}, with DRMIME~\citep{nan2020drmime} retraining its estimator for every pair. Two-step estimators~\citep{liao2020demi, letizia2024fdime} train a discriminator to separate joint from product of marginals samples and then recover the density ratio from its output, which after removing the class prior is a pointwise estimate~\citep{tsai2020pointwise}. These estimators are fitted to one joint distribution and must be retrained whenever it changes~\citep{dorent2025jsdlb}. In word embeddings, \citet{levy2014neural} showed that skip-gram with $k$ negative samples factorizes a PMI matrix shifted by $\log k$, the class-prior correction we also apply.

\section{Method}
\label{sec:method}
We construct SigMI in two steps. We first derive a PMI estimator from the prior-corrected SigLIP score, and make explicit that it recovers PMI under any class prior, as described in \cref{sec:siglip_bce,sec:bayes,sec:excess}. We then turn this estimator into a dense, solver-agnostic similarity measure for 3D multimodal image registration, trained without any real images, as described in \cref{sec:instantiation}.

\subsection{Preliminaries: the SigLIP objective}
\label{sec:prelim}
\paragraph{Sigmoid contrastive learning on paired data.}
SigLIP~\citep{zhai2023siglip,tschannen2025siglip2} learns representations from multimodal paired data, such as images and their captions. Two encoders $\varphi_\theta$ and $\psi_\theta$ map a batch of $B$ pairs $(u_i, v_i)$ to unit-norm embeddings $h_i = \varphi_\theta(u_i)$ and $g_i = \psi_\theta(v_i)$. Every combination $(i,j)$ in the batch is scored by an affine function of the cosine similarity,
\begin{equation}
    s_{ij} \;=\; t\,\langle h_i, g_j\rangle + b ,
    \label{eq:score}
\end{equation}
with a learned temperature $t > 0$ and a learned bias $b$. During training, scores of the $B$ matched pairs ($i = j$) are raised, while the $B(B-1)$ mismatched ones ($i\neq j$) are lowered.
The InfoNCE objective~\citep{oord2019infonce}, used for instance by CLIP~\citep{radford2021clip}, normalizes the unbiased scores over the batch with a softmax.
SigLIP instead treats each score as an independent binary decision, positive for paired elements and negative otherwise:
\begin{equation}
    \mathcal{L}_{\mathrm{SigLIP}}
    = -\frac{1}{B}\sum_{i=1}^{B}\sum_{j=1}^{B}
      \Bigl[ y_{ij}\log\sigma(s_{ij}) + (1-y_{ij})\log\bigl(1-\sigma(s_{ij})\bigr)\Bigr],
      \qquad y_{ij} = \mathbf{1}[i = j].
    \label{eq:siglip_loss}
\end{equation}
Since this loss is a sum over pairs, no normalization over the batch is needed.
\citet{zhai2023siglip} use this to reduce memory and scale the batch size, while outperforming CLIP at smaller batch sizes.

\noindent \textbf{Temperature and bias.}
The learnable bias $b$ has no counterpart in InfoNCE.
 \citet{zhai2023siglip} found that without it, the early optimization steps compensate for the many negatives. They also found that the learned bias increases as fewer negatives are present per positive~\citep{zhai2023siglip}. The objective, score and scalars above are SigLIP; the rest of this section is our construction.

\subsection{The SigLIP objective is a classification risk under an unbalanced prior}
\label{sec:siglip_bce}
Let $U$ and $V$ be random variables with joint distribution $p_{UV}$ and product of marginals $p_U \otimes p_V$. Let ${\mathrm{PMI} \triangleq \log \mathrm{d}p_{UV}/\mathrm{d}
p_U \otimes p_V}$ be the \emph{pointwise mutual information} (PMI), whose expectation under $p_{UV}$ is the mutual information $I[U;V]$.
 Following~\cite{dorent2025jsdlb}, consider the mixture model:
\begin{equation}
    (U,V) \mid Z{=}1 \sim p_{UV}, \qquad
    (U,V) \mid Z{=}0 \sim p_U \otimes p_V, \qquad
    Z \sim \mathcal{B}(\pi),
    \label{eq:mixture}
\end{equation}
with marginal $m_\pi = \pi p_{UV} + (1-\pi) p_U \otimes p_V$. The population risk of the discriminator $\sigma(s)$ is:
\begin{equation}
    \mathcal{L}_\pi(s) \;\triangleq\;
    -\,\pi \mathop{\mathbb{E}}_{p_{UV}}\!\left[\log \sigma\bigl(s(U,V)\bigr)\right]
    \;-\;(1-\pi) \mathop{\mathbb{E}}_{p_U \otimes p_V}\!\left[\log\bigl(1 - \sigma(s(U,V))\bigr)\right].
    \label{eq:pop_risk}
\end{equation}

Proofs of all results in this section are given in \cref{app:proofs}.

\begin{restatable}[Identification]{proposition}{restateIdentification}
\label{prop:siglip_is_bce}
Let the $B$ pairs of a batch be i.i.d.\ draws from $p_{UV}$. Then 
\begin{equation}
    \mathbb{E}\bigl[\mathcal{L}_{\mathrm{SigLIP}}\bigr] = B\,\mathcal{L}_{\pi}(s) \quad \textnormal{with } \pi = 1/B.
\end{equation}
More generally, weighting diagonal (joint) terms by $\pi/B$ and off-diagonal (product of marginals) terms by $(1-\pi)/\bigl(B(B-1)\bigr)$ yields $\mathcal{L}_\pi(s)$ for any $\pi \in (0,1)$ at fixed $B$.
\end{restatable}

The batch size thus determines the class prior, $\pi = 1/B$. The objective is unbalanced by construction, and severely at typical batch sizes. Because negatives are restricted to $i \neq j$, the negative sampling method for $p_U \otimes p_V$ corresponds to the derangement strategy from~\citep{letizia2024fdime} and avoids the fixed points that a random permutation would leave.

\subsection{SigMI: a pointwise MI estimator from the prior-corrected logit}
\label{sec:bayes}
We now build a PMI estimator from a trained SigLIP score.

\begin{restatable}[{Bayes-optimal score; as in~\citealp{gutmann2012noise, levy2014neural, liao2020demi, tsai2020pointwise}}]{theorem}{restateBayesScore}
\label{thm:bayes}
For every $\pi \in (0,1)$, the minimizer of $\mathcal{L}_\pi$ over measurable
scores is, $m_\pi$-almost everywhere,
\begin{equation}
    s^\star_\pi(u,v) \;=\; \mathrm{PMI}(u,v) \;+\; \log\frac{\pi}{1-\pi} .
    \label{eq:bayes_score}
\end{equation}
\end{restatable}

Our PMI estimator follows by evaluating that logit and removing the prior: for any score $s$ trained with the SigLIP objective, we define the SigMI estimate
\begin{equation}
    \widehat{\mathrm{PMI}}(u,v) \;\triangleq\; s(u,v) - \log\frac{\pi}{1-\pi} .
    \label{eq:estimator}
\end{equation}

\begin{corollary}[The training prior cancels]
\label[corollary]{cor:pi_invariance}
$\widehat{\mathrm{PMI}}$ is exact at the optimum for every prior: for any
$\pi_1,\pi_2 \in (0,1)$,
$s^\star_{\pi_1} - \log\frac{\pi_1}{1-\pi_1}
= s^\star_{\pi_2} - \log\frac{\pi_2}{1-\pi_2} = \mathrm{PMI}$.
\end{corollary}

Substituting the SigLIP score \cref{eq:score} into \cref{eq:estimator} gives the form we actually compute.

\begin{corollary}[{PMI is a shifted, temperature-scaled dot product; also in~\citealp{uchiyama2026clip}}]
\label[corollary]{cor:dot_product}
For the score \cref{eq:score},
\begin{equation}
    \widehat{\mathrm{PMI}}(u,v)
    \;=\; t\,\bigl\langle \varphi_\theta(u),\, \psi_\theta(v) \bigr\rangle
      \;+\; \tilde{b},
    \qquad
    \tilde{b} \;\triangleq\; b - \log\frac{\pi}{1-\pi} .
    \label{eq:pmi_dot}
\end{equation}
\end{corollary}

\paragraph{Range and offset.} The temperature and the bias are then determined quantities rather than free parameters.
Since $\langle \varphi_\theta(u), \psi_\theta(v)\rangle \in [-1,1]$, the estimates lie in $[\tilde b - t, \tilde b + t]$, an interval of width $2t$ nats centered on $\tilde b$. This interval bounds the representable range. It is attained only if the embeddings use the full cosine range, which the optima of the sigmoid loss need not do~\citep{lee2024sigmoid}. Writing $c$ and $r$ for the center and half-width of the PMI range $[\mathrm{PMI}_{\min}, \mathrm{PMI}_{\max}]$ to be represented, clipping can only be avoided if
\begin{equation}
    t \;\geq\; r
    \qquad \text{and} \qquad
    \lvert \tilde b - c \rvert \;\leq\; t - r .
    \label{eq:head_optimum}
\end{equation}
At the smallest admissible temperature, $t = r$, the offset must equal $c$, which
is nonzero in general: the expected value of PMI is $I[U;V] \geq 0$ under $p_{UV}$ and
$-D_{\mathrm{KL}}(p_U \otimes p_V \,\|\, p_{UV}) \leq 0$ under $p_U \otimes p_V$, and nothing makes its range
symmetric about zero. Fixing $b$ at the prior log odds, i.e.\ $\tilde b = 0$, would
require $t \geq r + \lvert c \rvert$, which is why $b$ must be learned, as in
SigLIP. Both $t$ and $\tilde b$ are read off the trained head, and estimates that accumulate at the edges of the used range signal clipping.

\paragraph{The bias as part of the estimate.}
\citet{zhai2023siglip} initialize $b = -10$ to start training close to the class prior. By \cref{thm:bayes} the trained score is PMI plus $\log\frac{\pi}{1-\pi}$, a constant set by the batch construction and not by the
data, which \cref{eq:estimator} removes whatever value~$b$ takes, leaving the offset~$\tilde b$.
\Cref{prop:siglip_is_bce} gives that constant as $-\log(B-1)$, which $-10$ matches only for batches of order $10^{4}$; we initialize $b$ such that $\tilde b = 0$ at the start of training.

\subsection{SigMI at finite capacity: excess risk controls the pointwise error}
\label{sec:excess}

\Cref{thm:bayes} describes the optimum, which a trained score $s$ only approaches. Let $\varepsilon = s - s^\star_\pi$ denote its logit error and $\Delta_\pi(s) \triangleq \mathcal{L}_\pi(s) - \mathcal{L}_\pi(s^\star_\pi) \geq 0$ its excess risk. Since \cref{eq:estimator} shifts $s$ and $s^\star_\pi$ by the same constant, $\widehat{\mathrm{PMI}} - \mathrm{PMI} = \varepsilon$. Bounding the error of the PMI estimate thus simplifies to bounding $\varepsilon$ by $\Delta_\pi(s)$, which training minimizes.

\begin{restatable}[{Excess risk is a Bregman divergence in the logit; cf.~\citealp{reid2010composite}}]{theorem}{restateExcessRisk}
\label{thm:excess}
With $A(z) = \log(1+e^{z})$,
\begin{equation}
    \Delta_\pi(s) \;=\; \mathop{\mathbb{E}}_{m_\pi}\!\left[
      A\bigl(s^\star_\pi + \varepsilon\bigr) - A\bigl(s^\star_\pi\bigr)
      - \varepsilon\,\sigma\bigl(s^\star_\pi\bigr) \right]
    \;=\; \tfrac{1}{2}\mathop{\mathbb{E}}_{m_\pi}\!\left[\sigma'(\xi)\,\varepsilon^2\right]
    \label{eq:bregman}
\end{equation}
for some $\xi$ between $s^\star_\pi$ and $s$. If moreover
$\lvert s\rvert, \lvert s^\star_\pi\rvert \leq M$, then with
$c_M = \sigma(M)\bigl(1-\sigma(M)\bigr)$,
\begin{equation}
    \tfrac{c_M}{2}\, \mathop{\mathbb{E}}_{m_\pi}\!\left[\varepsilon^2\right]
    \;\leq\; \Delta_\pi(s) \;\leq\;
    \tfrac{1}{8}\, \mathop{\mathbb{E}}_{m_\pi}\!\left[\varepsilon^2\right].
    \label{eq:two_sided}
\end{equation}
\end{restatable}

\begin{restatable}[Error under the joint, and the price of imbalance]{corollary}{restateErrorJoint}
\label{cor:transfer}
Under the hypotheses of \cref{thm:excess},
\begin{equation}
    \mathop{\mathbb{E}}_{p_{UV}}\!\left[\bigl(\widehat{\mathrm{PMI}} - \mathrm{PMI}\bigr)^2\right]
    \;\leq\; \frac{1}{\pi}\mathop{\mathbb{E}}_{m_\pi}\!\left[\varepsilon^2\right]
    \;\leq\; \frac{2\,\Delta_\pi(s)}{c_M\,\pi} .
    \label{eq:transfer}
\end{equation}
\end{restatable}

The estimate is therefore consistent: as the excess risk vanishes, $\widehat{\mathrm{PMI}}$ converges to PMI in mean square under the joint, with no assumption on class balance. The guarantee weakens as $\pi \to 0$, the price of
training with one positive per batch, which \cref{sec:exp_mi} tests directly.

\begin{figure*}[t]
  \centering
  \includegraphics[width=\textwidth]{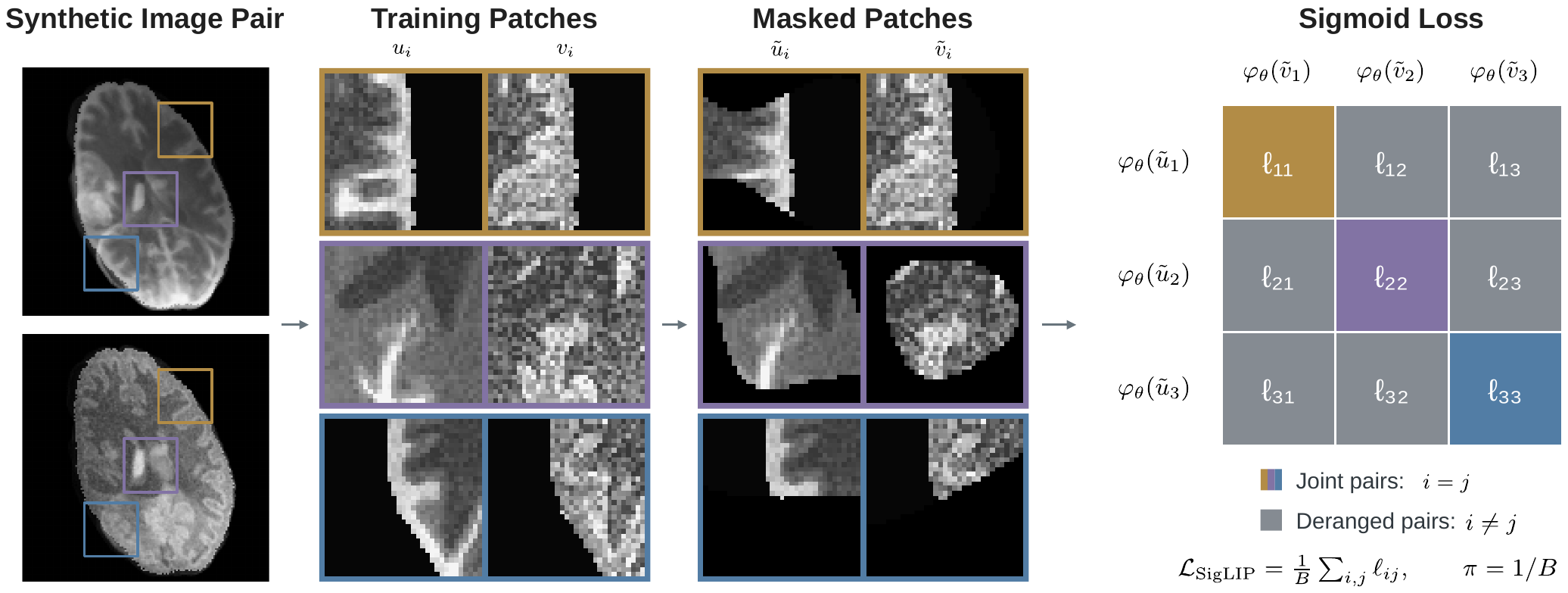}
  \caption{\textbf{Training pipeline.} Two independently rendered contrasts of
  the same synthetic brain provide matched 3D patches. Independently applied
  ellipsoidal masks break the correspondence shortcut via foreground silhouette.
  Diagonal elements of the sigmoid loss matrix are joint pairs, and off-diagonal
  elements form the deranged negative pairing required by
  \citet{letizia2024fdime}.}
  \label{fig:training-pipeline}
\end{figure*}

\subsection{SigMI as a dense similarity measure for 3D multimodal registration}
\label{sec:instantiation}
We define the joint distribution over pairs of co-located patches $(U,V)$ from two images whose underlying anatomy is perfectly aligned. Non-overlapping patches from different locations approximate the product of marginals, such that a batch of $B$ patch pairs trains the estimator under $\pi = 1/B$.

\paragraph{Synthetic training data.}
Sampling this joint distribution requires perfectly aligned multimodal images. Such pairs are rarely available for real data, since obtaining them requires solving the registration problem. An estimator trained on a real dataset would also be limited to the modalities and anatomies it contains. We instead train it on synthetic data only, following domain-randomized synthesis~\citep{hoffmann2022synthmorph, billot2023synthseg, dey2024anystar, dey2025anatomix, valabregue2026siam}, which provides perfect alignment by construction and contrast agnosticism. Using the generative model of \citet{valabregue2026siam}, only five brain label templates are upsampled to $0.25$~mm, strongly augmented by random erosion, dilation, affine and elastic deformations, and rendered at $0.75$~mm with two independent random contrasts. Each training pair is then resampled to a voxel spacing drawn uniformly between $1.5$ and $3.0$~mm, such that fixed-size patches cover anatomy at varying scales, contain heterogeneous intensities, and remain abstract enough to transfer beyond brain anatomy. Spatial augmentations are shared within a patch pair to preserve correspondence, and appearance augmentations are drawn independently per patch. Finally, trivially separable joint and product of marginals distributions yield strong classifiers but poor density-ratio estimates~\citep{rhodes2020telescoping}. Since a large fraction of patches partially contains background, the foreground silhouette alone would often reveal correspondence. We therefore randomly mask each patch with an independent, randomly deformed ellipsoidal field of view, forcing the estimator to rely on visible anatomy rather than silhouettes. The pipeline is illustrated in \cref{fig:training-pipeline} and detailed in \cref{app:data-pipeline}.

\paragraph{Shared, fully convolutional 3D encoder.}
A shared encoder maps each patch to an $L_2$-normalized embedding, and local PMI is estimated from the dot product of two embeddings with \cref{eq:pmi_dot}. The encoder is fully convolutional, and each embedding depends only on its receptive field, a cubic window centered at its location. We can therefore train it on patches of the size of its receptive field and apply it to whole images of arbitrary size, where a single forward pass returns a dense field of the same embeddings. Each batch of $B = 32$ patch pairs combines patches from several image pairs. We instantiate SigMI-R9, -R17, and -R33 (receptive fields of 9, 17, and 33 voxels). For registration, we evaluate local PMI at multiple locations and use its negative mean as the loss. Details on model architectures, optimization settings, and the application to registration are given in \cref{app:model-training}.

\section{Experiments}\label{sec:exp}
Below, we present experiments that evaluate SigMI as a pointwise MI estimator against ground truth (\cref{sec:exp_mi}), as a similarity measure across anatomies, modalities, and registration solvers (\cref{sec:exp_metrics}), against a matched InfoNCE model across training batch sizes (\cref{sec:exp_infonce}), and against complete registration methods (\cref{sec:exp_reg_full}).

\subsection{SigMI as a mutual information estimator}
\label{sec:exp_mi}

\begin{figure*}[t!]
  \centering
  \includegraphics[width=\textwidth]{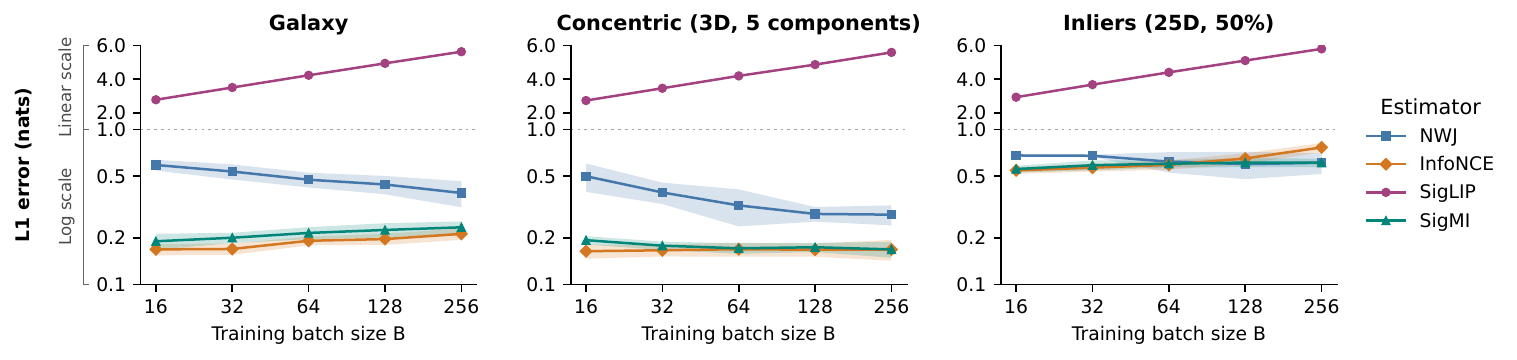}
  \caption{\textbf{SigMI is a competitive PMI estimator across training batch sizes.} Pairwise $L_1$ error on three BMI v2 tasks, as mean and standard deviation over seeds. The vertical axis is logarithmic below 1 nat and linear above. Without the prior correction, SigLIP is offset by $\log(B-1)$.}
  \label{fig:pmi-batch-size}
\end{figure*}

\paragraph{Setup.}

This experiment tests the claim of \cref{sec:bayes}: once corrected for the class prior, the SigLIP score estimates PMI whatever the training batch size. We use the 13 Bend and Mix Model tasks of the BMI v2 benchmark~\citep{czyz2025pmiprofiles}, whose ground-truth PMI is known for each pair, with 2,500 training and 2,500 test pairs per task. \emph{SigLIP} is an encoder-based critic trained with the sigmoid loss: two MLP encoders map $U$ and $V$ to unit-norm embeddings scored by \cref{eq:score}. \emph{SigMI} is the same model with the prior correction of \cref{eq:estimator}. We compare it with \emph{NWJ}~\citep{nguyen2010nwj}, whose optimal critic directly gives PMI, and with \emph{InfoNCE}~\citep{oord2019infonce}, trained with the same encoders, whose scores give PMI only after normalization over a reference set, here the test set. We report the pairwise $L_1$ error of the PMI estimates, averaged over 10 random seeds, for training batch sizes $B \in \{16, 32, 64, 128, 256\}$ (\cref{app:pmi_estimation}).

\paragraph{Results.}

\Cref{fig:pmi-batch-size} shows three representative tasks. Without the correction, the SigLIP score is offset by the log odds of the training prior ($\log(B-1)$). Its error thus grows with the batch size and exceeds 5.5 nats at $B = 256$ on all 13 tasks. With the correction, SigMI has a low error that stays nearly constant across batch sizes. At $B = 256$, its error never exceeds InfoNCE's by more than 0.09 nats on all tasks, and is lower on three. It is lower than that of NWJ on 10 of the 13 tasks. InfoNCE's estimate of a given pair depends on the reference set used to normalize it: with fewer than about $32$ reference samples, its error varies by several tenths of a nat across reference sets, and it stabilizes only with hundreds of samples (\cref{fig:pmi_reference_sets}). SigMI scores each pair on its own and has no such reliance, which is the setting of registration.

\begin{figure*}[t!]
  \centering
  \includegraphics[width=\textwidth]{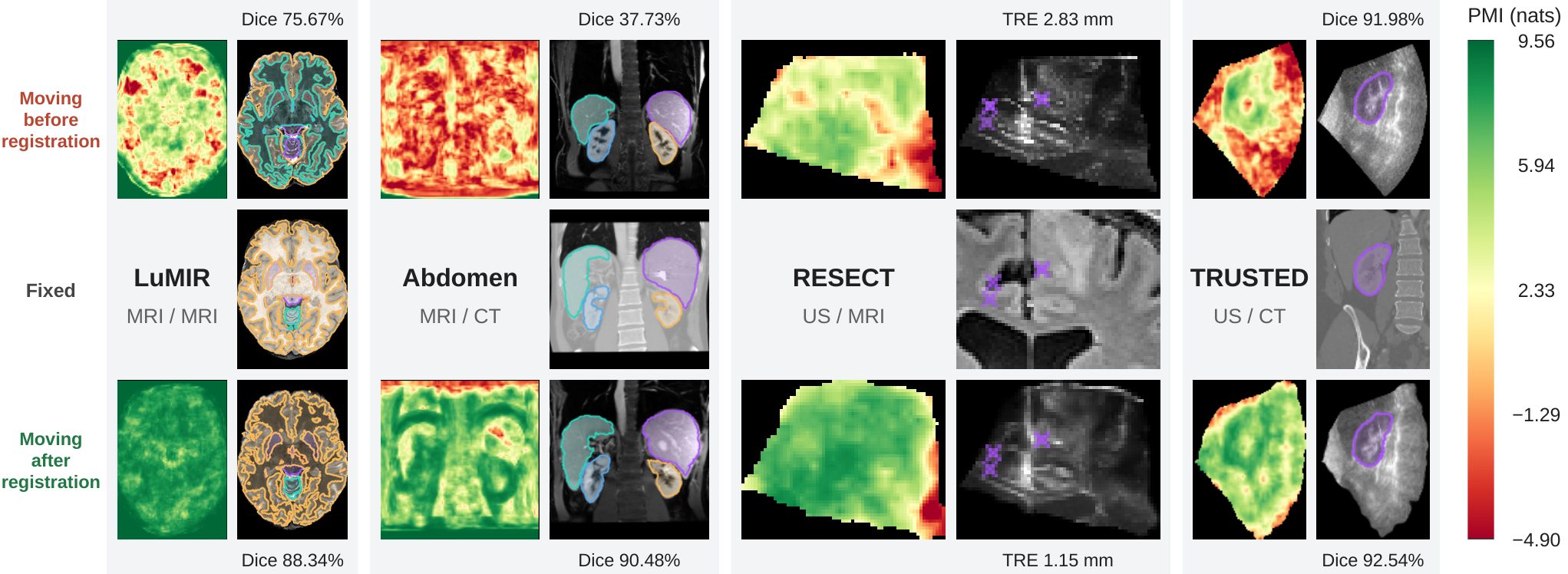}
  \caption{\textbf{Qualitative registration examples across four datasets.}
  Modalities are listed in moving/fixed order. Volume-wise Dice and TRE are
  reported for each sample before and after SigMI-R17 registration with
  MultiresSVF. At annotated regions, our calibrated SigMI estimator assigns low
  initial PMI to datasets with low initial alignment, and moderate PMI to
  better-aligned datasets.}
  \label{fig:qualitative-datasets}
\end{figure*}

\begin{table}[t!]
  \caption{\textbf{Comparison with other similarities.}
  Test set mean (standard deviation); best in bold, second-best underlined.
   $^{\dagger}$/$^{*}$: significantly worse/better than the best SigMI variant per solver and dataset (two-sided exact Wilcoxon signed-rank test, paired per annotation: per label and case for LuMIR ($n=180$) and Abdomen ($n=16$), per landmark and case for RESECT ($n=218$), and per kidney for TRUSTED ($n=47$); Holm-corrected over the six baselines per cell; $\alpha=0.05$).
  }
  \label{tab:solver-measure-comparison}
  \centering
  \setlength{\tabcolsep}{3pt}
  \begin{tabular*}{\linewidth}{@{\extracolsep{\fill}}llcccc@{}}
    \toprule
    & & LuMIR & Abdomen & RESECT & TRUSTED \\
    \cmidrule(lr){3-3}
    \cmidrule(lr){4-4}
    \cmidrule(lr){5-5}
    \cmidrule(lr){6-6}
    Solver & Similarity & Dice (\%) $\uparrow$ & Dice (\%) $\uparrow$ & TRE (mm) $\downarrow$ & Dice (\%) $\uparrow$ \\
    \midrule

     & Unregistered
     & $75.33~(3.88)$
     & $32.65~(11.39)$
     & $5.60~(4.45)$
     & $84.74~(3.89)$ \\

    \midrule

    \multirow{9}{*}{MultiresSVF}
     & Squared LNCC
     & $\underline{88.02}~(2.19)$
     & $66.89~(38.38)$
     & $4.60^{\dagger}~(4.62)$
     & $\underline{90.49}~(2.47)$ \\

     & Mattes MI
     & $86.93^{\dagger}~(3.18)$
     & $55.93^{\dagger}~(23.14)$
     & $5.18^{\dagger}~(4.52)$
     & $86.19^{\dagger}~(3.65)$ \\

     & NMI
     & $87.09^{\dagger}~(3.03)$
     & $63.63^{\dagger}~(23.19)$
     & $5.29^{\dagger}~(4.39)$
     & $85.91^{\dagger}~(3.69)$ \\

     & SRWCR
     & $87.84~(2.61)$
     & $65.79~(34.61)$
     & $4.34^{\dagger}~(5.09)$
     & $88.81^{\dagger}~(2.74)$ \\

     & MIND-SSC
     & $86.68^{\dagger}~(2.24)$
     & $78.98~(15.22)$
     & $\underline{3.53}~(3.58)$
     & $87.08^{\dagger}~(3.59)$ \\

     & Anatomix
     & $82.60^{\dagger}~(3.52)$
     & $37.76^{\dagger}~(11.19)$
     & $16.87^{\dagger}~(9.04)$
     & $85.09^{\dagger}~(3.08)$ \\

    \cmidrule(lr){2-6}

     & SigMI-R9
     & $\mathbf{88.19}~(2.43)$
     & $75.93~(14.79)$
     & $3.64~(4.41)$
     & $\mathbf{90.79}~(2.37)$ \\

     & SigMI-R17
     & $87.80~(2.37)$
     & $\underline{85.49}~(4.03)$
     & $\mathbf{3.22}~(4.24)$
     & $89.32~(2.59)$ \\

     & SigMI-R33
     & $85.82~(2.79)$
     & $\mathbf{87.65}~(1.73)$
     & $4.21~(3.57)$
     & $87.93~(3.03)$ \\

    \midrule

    \multirow{9}{*}{ConvexAdam}
     & Squared LNCC
     & $\mathbf{87.97}^{*}~(2.25)$
     & $\underline{73.75}~(16.05)$
     & $18.82^{\dagger}~(4.03)$
     & $82.25^{\dagger}~(3.65)$ \\

     & Mattes MI
     & $86.90~(2.94)$
     & $59.24~(18.37)$
     & $24.61^{\dagger}~(4.34)$
     & $82.52^{\dagger}~(3.95)$ \\

     & NMI
     & $86.88~(3.21)$
     & $59.36~(20.97)$
     & $22.07^{\dagger}~(3.86)$
     & $83.03^{\dagger}~(3.76)$ \\

     & SRWCR
     & $\underline{87.73}^{*}~(2.45)$
     & $65.16~(17.59)$
     & $22.89^{\dagger}~(5.22)$
     & $83.16^{\dagger}~(3.99)$ \\

     & MIND-SSC
     & $86.34^{\dagger}~(2.42)$
     & $\mathbf{81.72}^{*}~(9.74)$
     & $6.06^{\dagger}~(1.90)$
     & $85.16~(3.59)$ \\

     & Anatomix
     & $82.23^{\dagger}~(3.92)$
     & $40.02^{\dagger}~(20.06)$
     & $13.80^{\dagger}~(5.08)$
     & $74.33^{\dagger}~(7.15)$ \\

    \cmidrule(lr){2-6}

     & SigMI-R9
     & $87.24~(3.00)$
     & $64.60~(25.69)$
     & $5.50~(1.14)$
     & $\mathbf{85.81}~(3.53)$ \\

     & SigMI-R17
     & $86.32~(3.35)$
     & $60.23~(24.08)$
     & $\underline{3.84}~(1.22)$
     & $\underline{85.24}~(3.85)$ \\

     & SigMI-R33
     & $84.54~(3.74)$
     & $73.36~(12.09)$
     & $\mathbf{3.52}~(0.82)$
     & $83.53~(4.01)$ \\

    \midrule

    \multirow{9}{*}{FireANTs SyN}
     & Squared LNCC
     & $86.68~(2.77)$
     & $72.37~(17.67)$
     & $4.46^{\dagger}~(4.66)$
     & $89.16^{\dagger}~(2.92)$ \\

     & Mattes MI
     & $85.73^{\dagger}~(3.14)$
     & $58.10^{\dagger}~(22.92)$
     & $4.89^{\dagger}~(4.47)$
     & $84.77^{\dagger}~(3.88)$ \\

     & NMI
     & $86.42^{\dagger}~(3.11)$
     & $44.96^{\dagger}~(23.35)$
     & $4.99^{\dagger}~(4.43)$
     & $85.83^{\dagger}~(3.62)$ \\

     & SRWCR
     & $86.10^{\dagger}~(2.71)$
     & $57.12^{\dagger}~(26.48)$
     & $4.83^{\dagger}~(4.63)$
     & $87.31^{\dagger}~(3.10)$ \\

     & MIND-SSC
     & $86.60^{\dagger}~(2.38)$
     & $\mathbf{81.42}~(11.08)$
     & $\mathbf{2.51}^{*}~(3.08)$
     & $86.95^{\dagger}~(3.94)$ \\

     & Anatomix
     & $82.12^{\dagger}~(3.80)$
     & $40.73^{\dagger}~(23.96)$
     & $5.25^{\dagger}~(4.23)$
     & $84.92^{\dagger}~(3.59)$ \\

    \cmidrule(lr){2-6}

     & SigMI-R9
     & $\mathbf{87.18}~(3.27)$
     & $71.85~(20.42)$
     & $\underline{3.34}~(3.63)$
     & $\underline{89.34}~(3.12)$ \\

     & SigMI-R17
     & $\underline{86.95}~(2.78)$
     & $\underline{80.14}~(10.00)$
     & $3.35~(4.26)$
     & $\mathbf{89.94}~(3.11)$ \\

     & SigMI-R33
     & $86.62~(3.37)$
     & $78.21~(13.20)$
     & $3.81~(4.23)$
     & $88.21~(3.55)$ \\

    \bottomrule
  \end{tabular*}
\end{table}

\subsection{Evaluation across anatomies, modalities, and registration solvers}
\label{sec:exp_metrics}

\paragraph{Setup.} This experiment tests whether our SigMI estimator trained only on synthetic brain images transfers to real anatomies, modalities, and registration solvers. We use four public benchmarks: \emph{LuMIR} from Learn2Reg 2025~\citep{chen2026lumir} (27 brain MRI pairs with T1, high-field T1, and T2 sequences; Dice over 10 structures), \emph{Abdomen} from Learn2Reg 2021~\citep{hering2022learn2reg} (8 T1 MRI to CT pairs; Dice over liver, kidneys, and spleen), \emph{RESECT}~\citep{xiao2017resect} (brain FLAIR MRI to intra-operative ultrasound pairs from 22 patients; landmark TRE following the CuRIOUS 2018 protocol~\citep{xiao2020curious}), and \emph{TRUSTED}~\citep{ndzimbong2025trusted} (59 kidney CT to ultrasound pairs from 39 patients; Dice). Together, they cover brain and abdominal anatomy and four cross-modal pairs (T1--T2 MRI, MRI--CT, MRI--ultrasound, and CT--ultrasound). Validation/test splits contain 9/18, 4/4, 8/14, and 12/47 pairs, respectively (details in \cref{app:datasets}).

We evaluate each similarity measure with three solvers from widely used classes: \emph{MultiresSVF}~\citep{honkamaa2025locor}, a multi-resolution diffeomorphic solver using scaling and squaring~\citep{arsigny2006scalingsquaring}; \emph{ConvexAdam}~\citep{siebert2024convexadam}, combining convex optimization over a displacement cost volume with Adam instance optimization; and \emph{FireANTs SyN}~\citep{jena2026fireants}, which registers both images to a midpoint space as in ANTs SyN~\citep{avants2008antssynlocalncc,tustison2020antsx}. For each solver and measure, applicable learning rates and regularization weights are tuned on validation pairs; other settings are fixed per dataset and solver (details in \cref{app:reg_algorithms}).

SigMI-R9, -R17, and -R33 (\cref{sec:instantiation}) are compared with existing similarity measures from the families of \cref{sec:related}: local intensity dependence with squared LNCC~\citep{avants2008antssynlocalncc}, which assumes a locally affine relation, and SRWCR~\citep{gong2019swrcr}, a local correlation ratio weighted toward the window center; global MI with Mattes MI~\citep{mattes2001mi}, a histogram-based MI estimate as in \citet{viola1997alignment}, and NMI~\citep{studholme1999nmi}, which is less sensitive to partial image overlap; self-similarity with MIND-SSC~\citep{heinrich2012mind, heinrich2013ssc}; and learned features with Anatomix~\citep{dey2025anatomix}, which we use without the MIND-SSC concatenation to isolate its feature contribution (\cref{app:similarities}).

\paragraph{Results.} \Cref{tab:solver-measure-comparison} presents results on the held-out test pairs. SigMI-R9 improves upon the commonly used Mattes MI and NMI in all 12 dataset--solver combinations, significantly in 9: relative to Mattes MI, it gains 5 to 20 Dice points on Abdomen, 3.3 to 4.6 on TRUSTED, and 0.3 to 1.5 on LuMIR, and reduces the RESECT TRE by 1.5 to 19.1\,mm. Mattes MI, NMI, and Anatomix are weak on both ultrasound datasets, where ConvexAdam runs only its convex stage, so no tuned regularization can hide a poor measure. Further, a SigMI variant outperforms all baselines in 8 of the 12 combinations (R9 and R17 alone: 6 each) and gives the best result on three of the four datasets. In contrast, the strongest baseline changes with the dataset, from squared LNCC on LuMIR and most TRUSTED settings to MIND-SSC on Abdomen and RESECT, where MIND-SSC with FireANTs SyN reaches the best overall TRE of 2.51\,mm. Consequently, SigMI-R9 has the best average rank against the six baselines over the 12 combinations (1.8, against 2.8 for squared LNCC and 2.7 for MIND-SSC) and never ranks below fourth. We emphasize that these results are obtained with a single estimator per receptive field, trained without access to any real image. \Cref{fig:qualitative-datasets} shows qualitative registration examples and local PMI maps before and after registration.
Training without field-of-view masking is never significantly better and mainly degrades SigMI-R33 (\cref{app:masking_ablation}).

\subsection{Comparison with InfoNCE for medical image registration}
\label{sec:exp_infonce}

\paragraph{Setup.}
To compare SigMI to an InfoNCE baseline, we train the same encoder, changing only the objective to InfoNCE~\citep{oord2019infonce,radford2021clip} with learned temperature and no bias. Unlike SigMI, whose dot product is a PMI estimate in nats, InfoNCE identifies PMI only up to a normalizer~\citep{uchiyama2026clip}, which must be estimated on a reference set. Since registration scores each location without such a set, we use InfoNCE's scaled dot product directly as registration score, with the same hyperparameter optimization as in \cref{sec:exp_metrics}. We compare both objectives along two factors: the receptive field, with R9, R17, and R33 models trained at $B = 32$, and the training batch size, with R17 models trained at $B \in \{4, 8, 16, 32, 64\}$ and registered with MultiresSVF and the hyperparameters used for \cref{tab:infonce}.

\begin{figure*}[t!]
  \centering
  \includegraphics[width=\textwidth]{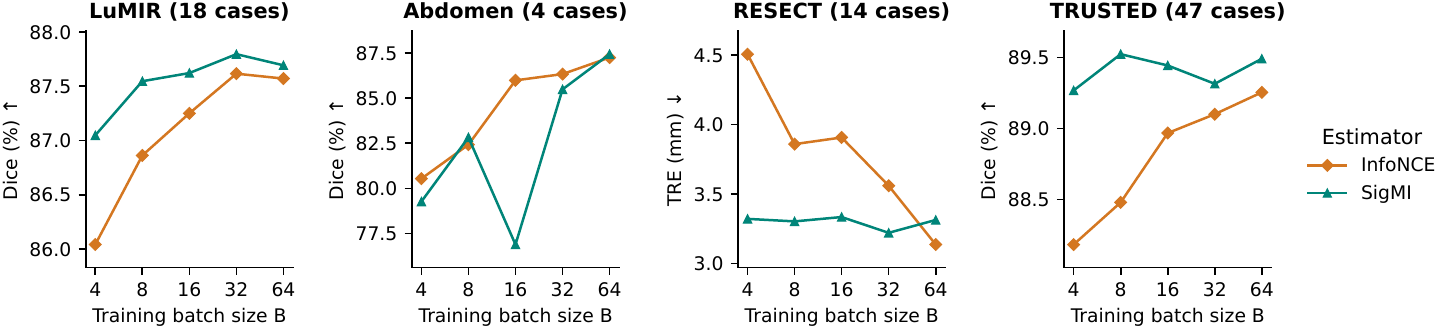}
  \caption{\textbf{SigMI vs.\ InfoNCE at varying batch sizes.} Test set means of R17 models, registered with MultiresSVF. SigMI's advantage over InfoNCE grows as the batch size shrinks. SigMI's Abdomen dip at $B = 16$ mostly stems from a single case (Dice 48.7\% vs.\ 79.4\% at $B = 32$).}
  \label{fig:batch-size}
\end{figure*}

\paragraph{Results and discussion.}
\Cref{tab:infonce} presents results across receptive fields. SigMI's advantage grows with the receptive field: counting significant differences (\cref{tab:infonce}), each objective wins 4 of the 12 settings at R9, while SigMI wins 8 at R17 and all 12 at R33, with no losses. Averaged over solvers, SigMI's gain grows monotonically with the receptive field on all datasets except Abdomen (4 cases). Across batch sizes, small batches hurt InfoNCE more than SigMI (\cref{fig:batch-size}), in line with \citet{zhai2023siglip}.

InfoNCE's objective is upper-bounded by $\log B$~\citep{poole2019bounds}, and this bound holds for each positive pair. Once the PMI of a positive pair is well above $\log B$, its softmax weight approaches 1 and its negatives receive little gradient, whereas the sigmoid loss scores each negative independently. Smaller batches lower this bound, and larger receptive fields can push more positive pairs above it, since co-located patches share at least as much information as they grow. This could explain why SigMI's advantage over InfoNCE grows as the batch size decreases and as the receptive field increases.

\begin{table}[t!]
  \caption{\textbf{SigMI vs.\ InfoNCE registration performance.} Test set mean (standard deviation) for MultiresSVF (SVF), ConvexAdam (CA), and FireANTs SyN (SyN) solvers. The better mean of each pair is shown in bold. $^{*}$: significantly better than counterpart (test of \cref{tab:solver-measure-comparison} with Holm correction over receptive fields).}
  \label{tab:infonce}
  \centering
  \small
  \setlength{\tabcolsep}{2pt}
  \begin{tabular*}{\linewidth}{@{\extracolsep{\fill}}llcccccccccccc@{}}
    \toprule
    & & \multicolumn{3}{c}{LuMIR} & \multicolumn{3}{c}{Abdomen} & \multicolumn{3}{c}{RESECT} & \multicolumn{3}{c}{TRUSTED} \\
    & & \multicolumn{3}{c}{Dice (\%) $\uparrow$} & \multicolumn{3}{c}{Dice (\%) $\uparrow$} & \multicolumn{3}{c}{TRE (mm) $\downarrow$} & \multicolumn{3}{c}{Dice (\%) $\uparrow$} \\
    \cmidrule(lr){3-5}
    \cmidrule(lr){6-8}
    \cmidrule(lr){9-11}
    \cmidrule(lr){12-14}
    RF & Similarity & SVF & CA & SyN & SVF & CA & SyN & SVF & CA & SyN & SVF & CA & SyN \\
    \midrule
    \multirow{4}{*}{R9} & \multirow{2}{*}{InfoNCE} & $88.11$ & $87.04$ & $\mathbf{87.46}^{*}$ & $71.62$ & $59.95$ & $68.67$ & $\mathbf{3.38}^{*}$ & $\mathbf{5.01}^{*}$ & $\mathbf{2.65}^{*}$ & $90.72$ & $85.33$ & $88.59$ \\
     & & {\scriptsize(2.40)} & {\scriptsize(3.17)} & {\scriptsize(3.22)} & {\scriptsize(15.66)} & {\scriptsize(24.14)} & {\scriptsize(13.36)} & {\scriptsize(4.15)} & {\scriptsize(1.14)} & {\scriptsize(2.98)} & {\scriptsize(2.50)} & {\scriptsize(3.72)} & {\scriptsize(3.57)} \\
     & \multirow{2}{*}{SigMI} & $\mathbf{88.19}$ & $\mathbf{87.24}^{*}$ & $87.18$ & $\mathbf{75.93}$ & $\mathbf{64.60}^{*}$ & $\mathbf{71.85}$ & $3.64$ & $5.50$ & $3.34$ & $\mathbf{90.79}$ & $\mathbf{85.81}^{*}$ & $\mathbf{89.34}^{*}$ \\
     & & {\scriptsize(2.43)} & {\scriptsize(3.00)} & {\scriptsize(3.27)} & {\scriptsize(14.79)} & {\scriptsize(25.69)} & {\scriptsize(20.42)} & {\scriptsize(4.41)} & {\scriptsize(1.14)} & {\scriptsize(3.63)} & {\scriptsize(2.37)} & {\scriptsize(3.53)} & {\scriptsize(3.12)} \\
    \midrule
    \multirow{4}{*}{R17} & \multirow{2}{*}{InfoNCE} & $87.62$ & $84.92$ & $\mathbf{87.20}$ & $\mathbf{86.33}$ & $57.11$ & $74.27$ & $3.56$ & $3.91$ & $3.93$ & $89.10$ & $84.24$ & $88.67$ \\
     & & {\scriptsize(2.63)} & {\scriptsize(4.00)} & {\scriptsize(2.71)} & {\scriptsize(2.59)} & {\scriptsize(22.88)} & {\scriptsize(13.69)} & {\scriptsize(4.91)} & {\scriptsize(1.19)} & {\scriptsize(3.46)} & {\scriptsize(2.75)} & {\scriptsize(4.26)} & {\scriptsize(2.99)} \\
     & \multirow{2}{*}{SigMI} & $\mathbf{87.80}^{*}$ & $\mathbf{86.32}^{*}$ & $86.95$ & $85.49$ & $\mathbf{60.23}$ & $\mathbf{80.14}^{*}$ & $\mathbf{3.22}^{*}$ & $\mathbf{3.84}$ & $\mathbf{3.35}^{*}$ & $\mathbf{89.32}^{*}$ & $\mathbf{85.24}^{*}$ & $\mathbf{89.94}^{*}$ \\
     & & {\scriptsize(2.37)} & {\scriptsize(3.35)} & {\scriptsize(2.78)} & {\scriptsize(4.03)} & {\scriptsize(24.08)} & {\scriptsize(10.00)} & {\scriptsize(4.24)} & {\scriptsize(1.22)} & {\scriptsize(4.26)} & {\scriptsize(2.59)} & {\scriptsize(3.85)} & {\scriptsize(3.11)} \\
    \midrule
    \multirow{4}{*}{R33} & \multirow{2}{*}{InfoNCE} & $83.86$ & $83.50$ & $85.15$ & $70.32$ & $69.35$ & $67.15$ & $5.31$ & $4.32$ & $4.60$ & $87.31$ & $81.64$ & $85.86$ \\
     & & {\scriptsize(2.85)} & {\scriptsize(3.72)} & {\scriptsize(4.27)} & {\scriptsize(5.76)} & {\scriptsize(15.04)} & {\scriptsize(15.95)} & {\scriptsize(4.68)} & {\scriptsize(1.84)} & {\scriptsize(4.88)} & {\scriptsize(3.06)} & {\scriptsize(4.82)} & {\scriptsize(3.53)} \\
     & \multirow{2}{*}{SigMI} & $\mathbf{85.82}^{*}$ & $\mathbf{84.54}^{*}$ & $\mathbf{86.62}^{*}$ & $\mathbf{87.65}^{*}$ & $\mathbf{73.36}^{*}$ & $\mathbf{78.21}^{*}$ & $\mathbf{4.21}^{*}$ & $\mathbf{3.52}^{*}$ & $\mathbf{3.81}^{*}$ & $\mathbf{87.93}^{*}$ & $\mathbf{83.53}^{*}$ & $\mathbf{88.21}^{*}$ \\
     & & {\scriptsize(2.79)} & {\scriptsize(3.74)} & {\scriptsize(3.37)} & {\scriptsize(1.73)} & {\scriptsize(12.09)} & {\scriptsize(13.20)} & {\scriptsize(3.57)} & {\scriptsize(0.82)} & {\scriptsize(4.23)} & {\scriptsize(3.03)} & {\scriptsize(4.01)} & {\scriptsize(3.55)} \\
    \bottomrule
  \end{tabular*}
\end{table}

\subsection{Comparison to full registration approaches}
\label{sec:exp_reg_full}

\paragraph{Setup.}
We combine SigMI with MultiresSVF, pick the strongest SigMI variant per dataset from
\cref{sec:exp_metrics} on validation sets, SigMI-R9 on LuMIR and SigMI-R17
on RESECT, and compare them against complete registration methods. \emph{multiGradICON}~\citep{demir2024multigradicon} is a registration
foundation model trained on CT and MRI datasets, which we refine with 50
iterations of instance optimization per pair. \emph{ANTs
SyN}~\citep{tustison2020antsx,avants2008antssynlocalncc} is a widely used
multi-resolution, symmetric diffeomorphic method, which we run with Mattes MI.
\emph{SynthMorph}~\citep{hoffmann2022synthmorph} is a
VoxelMorph~\citep{balakrishnan2019voxelmorph} variant trained on
domain-randomized random shapes, i.e., like SigMI, without real images.
\emph{LoCoR}~\citep{honkamaa2025locor} was designed with the MultiresSVF solver
and approximates a local correlation ratio with neural basis functions fitted to
each image pair jointly with the deformation. The hyperparameters of ANTs,
SynthMorph, and LoCoR are tuned on the validation pairs with the protocol of
\citet{honkamaa2025locor}, and multiGradICON uses its default instance
optimization (\cref{app:full_reg}).

\begin{figure*}[t!]
  \centering
  \includegraphics[width=\textwidth]{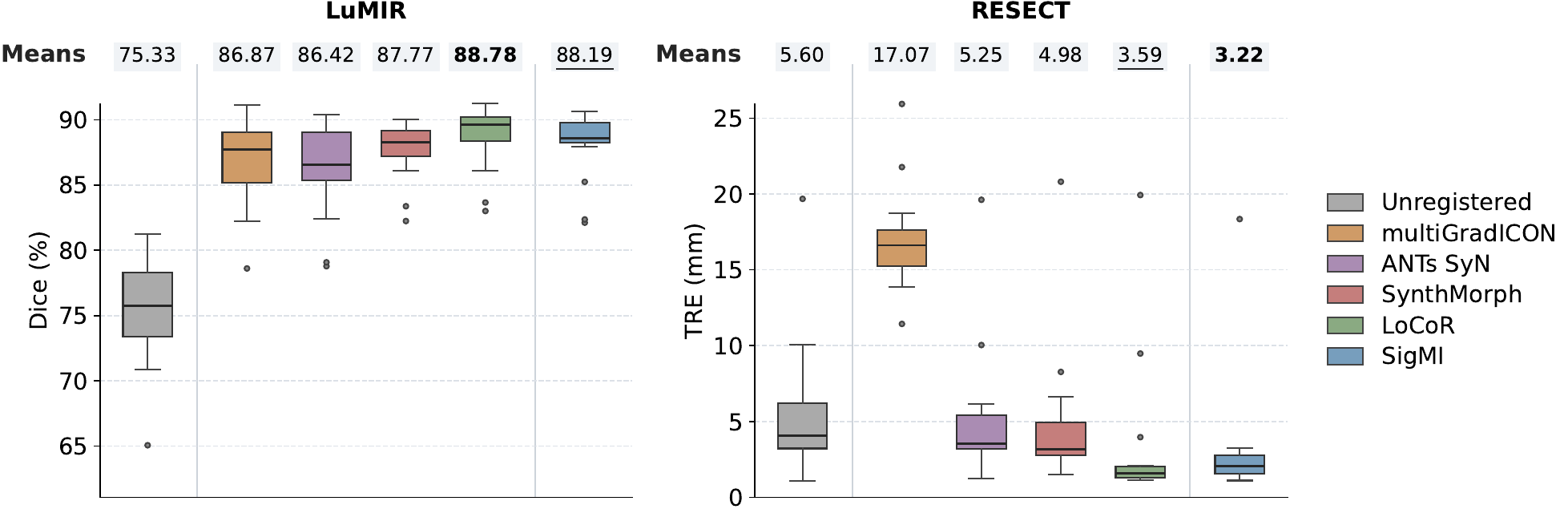}
  \caption{\textbf{Registration results for full registration approaches.} Boxes
  show the interquartile range (25th–75th percentiles), with the median marked
  by a horizontal line. Whiskers extend to the most extreme observations within
  1.5 times the interquartile range. Points indicate observations beyond the
  whiskers. SigMI shows strong registration performance and low variability on
  both datasets.}
  \label{fig:boxplots}
\end{figure*}

\paragraph{Results.}
\Cref{fig:boxplots} presents the results. LoCoR shows the best medians on both
datasets, with 89.62\% Dice on LuMIR and 1.61\,mm TRE on RESECT, followed by
SigMI with 89.56\% Dice and 2.04\,mm TRE, respectively. Since LoCoR shows three
negative outliers, SigMI wins RESECT when comparing means. SynthMorph performs
similarly on LuMIR, but shows higher variance and reduced performance on RESECT. SigMI
consistently shows better performance and lower variance than ANTs SyN and
multiGradICON. The latter, trained on CT and MRI only, does not transfer to
RESECT, where its mean TRE exceeds that of unregistered images (17.07 vs.\
5.60\,mm).

\section{Discussion and conclusion}
\label{sec:conclusion}
\paragraph{Limitations and future work.}
SigMI is trained once and then used as a fixed PMI estimator. While its consistency holds under the training distribution only (\cref{cor:transfer}), its use on real images assumes that an estimator trained on synthetic pairs remains valid. Experiments in \cref{sec:exp_metrics} support this assumption on four benchmarks without guaranteeing it for every anatomy or modality. Its range is also fixed at training time: estimates are bounded by $\tilde b \pm t$, or more narrowly if the embeddings do not use the full cosine range~\citep{lee2024sigmoid}. We did not observe any clipping in our experiments; on new data, a lower-bounded temperature such as $t = t_0 + \exp(s)$ could reduce the risk of clipping. Moreover, since patches from a few image pairs are drawn in each batch, the negative distribution is conditional on spacing and subject rather than the exact product of marginals. We argue here that since the estimator should focus on the anatomy and not the contrast nor the scale, this negative sampling approach can be interpreted as a hard negative mining strategy. Finally, our comparison tunes only learning rates and regularization weights for each similarity measure. Although this protocol treats all measures equally, tuning further solver settings for each measure, such as the regularizer type or the ConvexAdam search range, could improve their results.

\paragraph{Conclusion.}
The sigmoid contrastive objective, usually adopted for its scalability, retains an information-theoretic interpretation: once the log odds of the class prior are removed, the SigLIP score is a pointwise MI estimator under any class prior, whose temperature and bias bound its range. Applied to multimodal image registration, SigMI provides a local measure of dependence without the additional assumptions of localized MI estimators, and with the information-theoretic meaning that learned similarity measures lack. In practice, trained only on synthetic images from five brain templates, a SigMI variant is best in 8 of 12 dataset-solver combinations (R9 and R17 alone: 6 each), across brain and abdominal anatomy and four cross-modal pairs including ultrasound. When combined with existing registration solvers, our plug-and-play registration measure is competitive with established end-to-end methods that jointly design solvers and measures.

\subsection*{Acknowledgments}
This work was supported by ANR through the ``Investissements d'avenir'' program (ANR-10-IAIHU-06, ANR-19-P3IA-0001, PRAIRIE 3IA Institute), the ``France 2030'' program (ANR-23-IACL-0008, PRAIRIE-PSAI). The ARAMIS Lab is affiliated with DIM C-BRAINS, funded by the Conseil R\'egional d'Ile-de-France. This work was performed using HPC resources from GENCI-IDRIS (Grant 2026-AD011017987). RD received Marie Sk\l{}odowska-Curie grant No. 101154248 (SafeREG). NH was supported in part by the NIH grant K25EB035166.

\subsection*{AI use statement}

We have used AI for the following aspects of our work: For the implementation of
our experiments, we partially relied on agentic coding tools. All generated code
was checked manually by at least one author, and its output was sanity checked
if applicable. For instance, we used coding tools to wrap baseline methods for
our modular registration setup and checked that their outputs are numerically
equal to running the original code. We also used coding tools to generate
figures and tables and checked that the displayed information is equal to the
output logs of our experiments. We used chatbots with web-search capabilities to
propose related work beyond our manual literature review. We also used chatbots
to suggest directions for our theoretical analysis. We drafted the proofs and had them reviewed by a chatbot.
The writing of the final proofs was polished by a chatbot and verified by the authors. During the writing
process, we drafted the sections in the main manuscript ourselves and employed AI agents to iterate over the drafts for some sections before
writing the final versions ourselves.

Our synthetic data is generated using a procedural rendering pipeline. Therefore,
AI-based data generation does not apply to our work.

We take responsibility for the final content of this work, including text,
claims, or artifacts produced with the aid of generative AI.

\subsection*{Ethics statement}

All experiments used publicly available medical imaging datasets in accordance
with their licenses and terms of use. Our method itself does not raise ethical
concerns.

\subsection*{Reproducibility statement}

Our code and trained weights are available at
\url{https://github.com/aramis-lab/SigMI}. Our training data is
generated using publicly available work \citep{valabregue2026siam}. All
experimental data is publicly available or can be generated using our code with
the included random seeds
\citep{czyz2025pmiprofiles,dufumier2022openbhb,taha2023magnetic,marcus2007open,hering2022learn2reg,xiao2017resect,ndzimbong2025trusted}.
In addition to the code, \cref{app:setup} describes experimental setups in
detail. Consequently, all experiments can be reproduced up to floating point
errors caused by non-deterministic code execution on GPUs.

\bibliographystyle{plainnat}
\bibliography{references}

\begin{thebibliography}{66}
\providecommand{\natexlab}[1]{#1}
\providecommand{\url}[1]{\texttt{#1}}
\expandafter\ifx\csname urlstyle\endcsname\relax
  \providecommand{\doi}[1]{doi: #1}\else
  \providecommand{\doi}{doi: \begingroup \urlstyle{rm}\Url}\fi

\bibitem[Arsigny et~al.(2006)Arsigny, Commowick, Pennec, and
  Ayache]{arsigny2006scalingsquaring}
Vincent Arsigny, Olivier Commowick, Xavier Pennec, and Nicholas Ayache.
\newblock A log-euclidean framework for statistics on diffeomorphisms.
\newblock In \emph{International Conference on Medical Image Computing and
  Computer-Assisted Intervention}, pages 924--931. Springer, 2006.

\bibitem[Avants et~al.(2008)Avants, Epstein, Grossman, and
  Gee]{avants2008antssynlocalncc}
B.B. Avants, C.L. Epstein, M.~Grossman, and J.C. Gee.
\newblock Symmetric diffeomorphic image registration with cross-correlation:
  Evaluating automated labeling of elderly and neurodegenerative brain.
\newblock \emph{Medical Image Analysis}, 12\penalty0 (1):\penalty0 26--41,
  2008.
\newblock ISSN 1361-8415.
\newblock \doi{https://doi.org/10.1016/j.media.2007.06.004}.
\newblock Special Issue on The Third International Workshop on Biomedical Image
  Registration – WBIR 2006.

\bibitem[Balakrishnan et~al.(2019)Balakrishnan, Zhao, Sabuncu, Guttag, and
  Dalca]{balakrishnan2019voxelmorph}
Guha Balakrishnan, Amy Zhao, Mert~R Sabuncu, John Guttag, and Adrian~V Dalca.
\newblock Voxelmorph: a learning framework for deformable medical image
  registration.
\newblock \emph{IEEE transactions on medical imaging}, 38\penalty0
  (8):\penalty0 1788--1800, 2019.

\bibitem[Belghazi et~al.(2018)Belghazi, Baratin, Rajeshwar, Ozair, Bengio,
  Courville, and Hjelm]{belghazi2018mine}
Mohamed~Ishmael Belghazi, Aristide Baratin, Sai Rajeshwar, Sherjil Ozair,
  Yoshua Bengio, Aaron Courville, and Devon Hjelm.
\newblock Mutual information neural estimation.
\newblock In \emph{International conference on machine learning}, pages
  531--540. PMLR, 2018.

\bibitem[Billot et~al.(2023)Billot, Greve, Puonti, Thielscher, Van~Leemput,
  Fischl, Dalca, Iglesias, et~al.]{billot2023synthseg}
Benjamin Billot, Douglas~N Greve, Oula Puonti, Axel Thielscher, Koen
  Van~Leemput, Bruce Fischl, Adrian~V Dalca, Juan~Eugenio Iglesias, et~al.
\newblock Synthseg: Segmentation of brain mri scans of any contrast and
  resolution without retraining.
\newblock \emph{Medical image analysis}, 86:\penalty0 102789, 2023.

\bibitem[Cardoso et~al.(2022)Cardoso, Li, Brown, Ma, Kerfoot, Wang, Murrey,
  Myronenko, Zhao, Yang, et~al.]{cardoso2022monai}
M~Jorge Cardoso, Wenqi Li, Richard Brown, Nic Ma, Eric Kerfoot, Yiheng Wang,
  Benjamin Murrey, Andriy Myronenko, Can Zhao, Dong Yang, et~al.
\newblock Monai: An open-source framework for deep learning in healthcare.
\newblock \emph{arXiv preprint arXiv:2211.02701}, 2022.

\bibitem[Chen et~al.(2026)Chen, Wei, Honkamaa, Marttinen, Zhang, Liu, Zhou,
  Tan, Wang, Wang, et~al.]{chen2026lumir}
Junyu Chen, Shuwen Wei, Joel Honkamaa, Pekka Marttinen, Hang Zhang, Min Liu,
  Yichao Zhou, Zuopeng Tan, Zhuoyuan Wang, Yi~Wang, et~al.
\newblock Beyond the lumir challenge: The pathway to foundational registration
  models.
\newblock \emph{Medical Image Analysis}, page 104175, 2026.

\bibitem[Cowen-Rivers et~al.(2022)Cowen-Rivers, Lyu, Tutunov, Wang, Grosnit,
  Griffiths, Maraval, Jianye, Wang, Peters, et~al.]{cowen2022hebo}
Alexander~I Cowen-Rivers, Wenlong Lyu, Rasul Tutunov, Zhi Wang, Antoine
  Grosnit, Ryan~Rhys Griffiths, Alexandre~Max Maraval, Hao Jianye, Jun Wang,
  Jan Peters, et~al.
\newblock Hebo: Pushing the limits of sample-efficient hyper-parameter
  optimisation.
\newblock \emph{Journal of Artificial Intelligence Research}, 74:\penalty0
  1269--1349, 2022.

\bibitem[Czy{\.z} et~al.(2025)Czy{\.z}, Grabowski, Vogt, Beerenwinkel, and
  Marx]{czyz2025pmiprofiles}
Pawe{\l} Czy{\.z}, Frederic Grabowski, Julia~E Vogt, Niko Beerenwinkel, and
  Alexander Marx.
\newblock On the properties and estimation of pointwise mutual information
  profiles.
\newblock \emph{Transactions on Machine Learning Research}, 2025.
\newblock ISSN 2835-8856.
\newblock URL \url{https://openreview.net/forum?id=LdflD41Gn8}.

\bibitem[Demir et~al.(2024)Demir, Tian, Greer, Kwitt, Vialard, Est{\'e}par,
  Bouix, Rushmore, Ebrahim, and Niethammer]{demir2024multigradicon}
Ba{\c{s}}ar Demir, Lin Tian, Hastings Greer, Roland Kwitt,
  Fran{\c{c}}ois-Xavier Vialard, Ra{\'u}l San~Jos{\'e} Est{\'e}par, Sylvain
  Bouix, Richard Rushmore, Ebrahim Ebrahim, and Marc Niethammer.
\newblock Multigradicon: A foundation model for multimodal medical image
  registration.
\newblock In \emph{International Workshop on Biomedical Image Registration},
  pages 3--18. Springer, 2024.

\bibitem[Dey et~al.(2022)Dey, Schlemper, Salehi, Zhou, Gerig, and
  Sofka]{dey2022contrareg}
Neel Dey, Jo~Schlemper, Seyed Sadegh~Mohseni Salehi, Bo~Zhou, Guido Gerig, and
  Michal Sofka.
\newblock Contrareg: Contrastive learning of multi-modality unsupervised
  deformable image registration.
\newblock In \emph{International conference on medical image computing and
  computer-assisted intervention}, pages 66--77. Springer, 2022.

\bibitem[Dey et~al.(2024)Dey, Abulnaga, Billot, Turk, Grant, Dalca, and
  Golland]{dey2024anystar}
Neel Dey, Mazdak Abulnaga, Benjamin Billot, Esra~Abaci Turk, Ellen Grant,
  Adrian~V Dalca, and Polina Golland.
\newblock Anystar: Domain randomized universal star-convex 3d instance
  segmentation.
\newblock In \emph{Proceedings of the IEEE/CVF Winter Conference on
  Applications of Computer Vision}, pages 7593--7603, 2024.

\bibitem[Dey et~al.(2025)Dey, Billot, Wong, Wang, Ren, Grant, Dalca, and
  Golland]{dey2025anatomix}
Neel Dey, Benjamin Billot, Hallee Wong, Clinton Wang, Mengwei Ren, Ellen Grant,
  Adrian Dalca, and Polina Golland.
\newblock Learning general-purpose biomedical volume representations using
  randomized synthesis.
\newblock In \emph{International Conference on Learning Representations},
  volume 2025, pages 32033--32064, 2025.

\bibitem[Dorent et~al.(2025)Dorent, Golland, and Wells]{dorent2025jsdlb}
Reuben Dorent, Polina Golland, and William~(Sandy) Wells.
\newblock Connecting jensen\textendash shannon and kullback\textendash leibler
  divergences: A new bound for representation learning.
\newblock In D.~Belgrave, C.~Zhang, H.~Lin, R.~Pascanu, P.~Koniusz,
  M.~Ghassemi, and N.~Chen, editors, \emph{Advances in Neural Information
  Processing Systems}, volume 38, Main Conference, pages 48356--48389. Curran
  Associates, Inc., 2025.
\newblock \doi{10.52202/085713-1614}.

\bibitem[Dufumier et~al.(2022)Dufumier, Grigis, Victor, Ambroise, Frouin, and
  Duchesnay]{dufumier2022openbhb}
Benoit Dufumier, Antoine Grigis, Julie Victor, Corentin Ambroise, Vincent
  Frouin, and Edouard Duchesnay.
\newblock Openbhb: a large-scale multi-site brain mri data-set for age
  prediction and debiasing.
\newblock \emph{NeuroImage}, 263:\penalty0 119637, 2022.

\bibitem[Gong et~al.(2018)Gong, Zhang, Duan, Du, Liu, Chen, and
  Zheng]{gong2019swrcr}
Lun Gong, Cheng Zhang, Luwen Duan, Xueying Du, Hanqiu Liu, Xinjian Chen, and
  Jian Zheng.
\newblock Nonrigid image registration using spatially region-weighted
  correlation ratio and gpu-acceleration.
\newblock \emph{IEEE journal of biomedical and health informatics}, 23\penalty0
  (2):\penalty0 766--778, 2018.

\bibitem[Gutmann and Hyv{\"a}rinen(2012)]{gutmann2012noise}
Michael~U Gutmann and Aapo Hyv{\"a}rinen.
\newblock Noise-contrastive estimation of unnormalized statistical models, with
  applications to natural image statistics.
\newblock \emph{Journal of machine learning research}, 13\penalty0 (2), 2012.

\bibitem[He et~al.(2016)He, Zhang, Ren, and Sun]{he2016resnet}
Kaiming He, Xiangyu Zhang, Shaoqing Ren, and Jian Sun.
\newblock Deep residual learning for image recognition.
\newblock In \emph{Proceedings of the IEEE Conference on Computer Vision and
  Pattern Recognition (CVPR)}, June 2016.

\bibitem[Heinrich et~al.(2012)Heinrich, Jenkinson, Bhushan, Matin, Gleeson,
  Brady, and Schnabel]{heinrich2012mind}
Mattias~P Heinrich, Mark Jenkinson, Manav Bhushan, Tahreema Matin, Fergus~V
  Gleeson, Michael Brady, and Julia~A Schnabel.
\newblock Mind: Modality independent neighbourhood descriptor for multi-modal
  deformable registration.
\newblock \emph{Medical image analysis}, 16\penalty0 (7):\penalty0 1423--1435,
  2012.

\bibitem[Heinrich et~al.(2013)Heinrich, Jenkinson, Papie{\.z}, Brady, and
  Schnabel]{heinrich2013ssc}
Mattias~Paul Heinrich, Mark Jenkinson, Bartlomiej~W Papie{\.z}, Sir~Michael
  Brady, and Julia~A Schnabel.
\newblock Towards realtime multimodal fusion for image-guided interventions
  using self-similarities.
\newblock In \emph{International conference on medical image computing and
  computer-assisted intervention}, pages 187--194. Springer, 2013.

\bibitem[Hering et~al.(2022)Hering, Hansen, Mok, Chung, Siebert, H{\"a}ger,
  Lange, Kuckertz, Heldmann, Shao, et~al.]{hering2022learn2reg}
Alessa Hering, Lasse Hansen, Tony~CW Mok, Albert~CS Chung, Hanna Siebert,
  Stephanie H{\"a}ger, Annkristin Lange, Sven Kuckertz, Stefan Heldmann, Wei
  Shao, et~al.
\newblock Learn2reg: comprehensive multi-task medical image registration
  challenge, dataset and evaluation in the era of deep learning.
\newblock \emph{IEEE Transactions on Medical Imaging}, 42\penalty0
  (3):\penalty0 697--712, 2022.

\bibitem[Hoffmann et~al.(2021)Hoffmann, Billot, Greve, Iglesias, Fischl, and
  Dalca]{hoffmann2022synthmorph}
Malte Hoffmann, Benjamin Billot, Douglas~N Greve, Juan~Eugenio Iglesias, Bruce
  Fischl, and Adrian~V Dalca.
\newblock Synthmorph: learning contrast-invariant registration without acquired
  images.
\newblock \emph{IEEE transactions on medical imaging}, 41\penalty0
  (3):\penalty0 543--558, 2021.

\bibitem[Honkamaa and Marttinen(2025)]{honkamaa2025locor}
Joel Honkamaa and Pekka Marttinen.
\newblock New multimodal similarity measure for image registration via modeling
  local functional dependence with linear combination of learned basis
  functions.
\newblock In \emph{International Conference on Medical Image Computing and
  Computer-Assisted Intervention}, pages 399--408. Springer, 2025.

\bibitem[Jena et~al.(2026)Jena, Chaudhari, and Gee]{jena2026fireants}
Rohit Jena, Pratik Chaudhari, and James~C Gee.
\newblock Adaptive riemannian optimization for multi-scale diffeomorphic
  matching.
\newblock \emph{Nature Communications}, 17\penalty0 (1):\penalty0 4774, 2026.

\bibitem[Juvekar et~al.(2024)Juvekar, Dorent, K{\"o}gl, Torio, Barr, Rigolo,
  Galvin, Jowkar, Kazi, Haouchine, et~al.]{juvekar2024remind}
Parikshit Juvekar, Reuben Dorent, Fryderyk K{\"o}gl, Erickson Torio, Colton
  Barr, Laura Rigolo, Colin Galvin, Nick Jowkar, Anees Kazi, Nazim Haouchine,
  et~al.
\newblock Remind: The brain resection multimodal imaging database.
\newblock \emph{Scientific data}, 11\penalty0 (1):\penalty0 494, 2024.

\bibitem[Khosla et~al.(2020)Khosla, Teterwak, Wang, Sarna, Tian, Isola,
  Maschinot, Liu, and Krishnan]{khosla2020supervised}
Prannay Khosla, Piotr Teterwak, Chen Wang, Aaron Sarna, Yonglong Tian, Phillip
  Isola, Aaron Maschinot, Ce~Liu, and Dilip Krishnan.
\newblock Supervised contrastive learning.
\newblock \emph{Advances in neural information processing systems},
  33:\penalty0 18661--18673, 2020.

\bibitem[Klein et~al.(2008)Klein, Van Der~Heide, Lips, Van~Vulpen, Staring, and
  Pluim]{klein2008localizedmi}
Stefan Klein, Uulke~A Van Der~Heide, Irene~M Lips, Marco Van~Vulpen, Marius
  Staring, and Josien~PW Pluim.
\newblock Automatic segmentation of the prostate in 3d mr images by atlas
  matching using localized mutual information.
\newblock \emph{Medical physics}, 35\penalty0 (4):\penalty0 1407--1417, 2008.

\bibitem[Lee et~al.(2024)Lee, Chang, and Sohn]{lee2024sigmoid}
Chungpa Lee, Joonhwan Chang, and Jy-yong Sohn.
\newblock Analysis of using sigmoid loss for contrastive learning.
\newblock In \emph{International Conference on Artificial Intelligence and
  Statistics}, pages 1747--1755. PMLR, 2024.

\bibitem[Letizia et~al.(2024)Letizia, Novello, and Tonello]{letizia2024fdime}
Nunzio~A Letizia, Nicola Novello, and Andrea~M Tonello.
\newblock Mutual information estimation via $ f $-divergence and data
  derangements.
\newblock \emph{Advances in Neural Information Processing Systems},
  37:\penalty0 105114--105150, 2024.

\bibitem[Levy and Goldberg(2014)]{levy2014neural}
Omer Levy and Yoav Goldberg.
\newblock Neural word embedding as implicit matrix factorization.
\newblock \emph{Advances in neural information processing systems}, 27, 2014.

\bibitem[Liao et~al.(2020)Liao, Moyer, Golland, and Wells]{liao2020demi}
Ruizhi Liao, Daniel Moyer, Polina Golland, and William~M Wells.
\newblock Demi: Discriminative estimator of mutual information.
\newblock \emph{arXiv preprint arXiv:2010.01766}, 2020.

\bibitem[Loeckx et~al.(2009)Loeckx, Slagmolen, Maes, Vandermeulen, and
  Suetens]{loeckx2010cmi}
Dirk Loeckx, Pieter Slagmolen, Frederik Maes, Dirk Vandermeulen, and Paul
  Suetens.
\newblock Nonrigid image registration using conditional mutual information.
\newblock \emph{IEEE transactions on medical imaging}, 29\penalty0
  (1):\penalty0 19--29, 2009.

\bibitem[Maes et~al.(1997)Maes, Collignon, Vandermeulen, Marchal, and
  Suetens]{maes1997mi}
Frederik Maes, Andre Collignon, Dirk Vandermeulen, Guy Marchal, and Paul
  Suetens.
\newblock Multimodality image registration by maximization of mutual
  information.
\newblock \emph{IEEE transactions on Medical Imaging}, 16\penalty0
  (2):\penalty0 187--198, 1997.

\bibitem[Marcus et~al.(2007)Marcus, Wang, Parker, Csernansky, Morris, and
  Buckner]{marcus2007open}
Daniel~S Marcus, Tracy~H Wang, Jamie Parker, John~G Csernansky, John~C Morris,
  and Randy~L Buckner.
\newblock Open access series of imaging studies (oasis): cross-sectional mri
  data in young, middle aged, nondemented, and demented older adults.
\newblock \emph{Journal of cognitive neuroscience}, 19\penalty0 (9):\penalty0
  1498--1507, 2007.

\bibitem[Mattes et~al.(2001)Mattes, Haynor, Vesselle, Lewellyn, and
  Eubank]{mattes2001mi}
David Mattes, David~R Haynor, Hubert Vesselle, Thomas~K Lewellyn, and William
  Eubank.
\newblock Nonrigid multimodality image registration.
\newblock In \emph{Medical imaging 2001: image processing}, volume 4322, pages
  1609--1620. Spie, 2001.

\bibitem[Mok et~al.(2024)Mok, Li, Bai, Zhang, Liu, Zhou, Yan, Jin, Shi, Yin,
  et~al.]{mok2024masir}
Tony~CW Mok, Zi~Li, Yunhao Bai, Jianpeng Zhang, Wei Liu, Yan-Jie Zhou, Ke~Yan,
  Dakai Jin, Yu~Shi, Xiaoli Yin, et~al.
\newblock Modality-agnostic structural image representation learning for
  deformable multi-modality medical image registration.
\newblock In \emph{2024 IEEE/CVF conference on computer vision and pattern
  recognition (CVPR)}, pages 11215--11225. IEEE, 2024.

\bibitem[Nan et~al.(2020)Nan, Tennant, Rubin, and Ray]{nan2020drmime}
Abhishek Nan, Matthew Tennant, Uriel Rubin, and Nilanjan Ray.
\newblock Drmime: Differentiable mutual information and matrix exponential for
  multi-resolution image registration.
\newblock In \emph{Medical Imaging with Deep Learning}, pages 527--543. PMLR,
  2020.

\bibitem[Ndzimbong et~al.(2025)Ndzimbong, Fourniol, Themyr, Thome, Keeza,
  Sauer, Pi{\'e}chaud, M{\'e}jean, Marescaux, George,
  et~al.]{ndzimbong2025trusted}
William Ndzimbong, Cyril Fourniol, Loic Themyr, Nicolas Thome, Yvonne Keeza,
  Beno{\^\i}t Sauer, Pierre-Thierry Pi{\'e}chaud, Arnaud M{\'e}jean, Jacques
  Marescaux, Daniel George, et~al.
\newblock Trusted: The paired 3d transabdominal ultrasound and ct human data
  for kidney segmentation and registration research.
\newblock \emph{Scientific Data}, 12\penalty0 (1):\penalty0 615, 2025.

\bibitem[Nguyen et~al.(2010)Nguyen, Wainwright, and Jordan]{nguyen2010nwj}
XuanLong Nguyen, Martin~J Wainwright, and Michael~I Jordan.
\newblock Estimating divergence functionals and the likelihood ratio by convex
  risk minimization.
\newblock \emph{IEEE Transactions on Information Theory}, 56\penalty0
  (11):\penalty0 5847--5861, 2010.

\bibitem[Oord et~al.(2018)Oord, Li, and Vinyals]{oord2019infonce}
Aaron van~den Oord, Yazhe Li, and Oriol Vinyals.
\newblock Representation learning with contrastive predictive coding.
\newblock \emph{arXiv preprint arXiv:1807.03748}, 2018.

\bibitem[Pielawski et~al.(2020)Pielawski, Wetzer, {\"O}fverstedt, Lu,
  W{\"a}hlby, Lindblad, and Sladoje]{pielawski2020comir}
Nicolas Pielawski, Elisabeth Wetzer, Johan {\"O}fverstedt, Jiahao Lu, Carolina
  W{\"a}hlby, Joakim Lindblad, and Natasa Sladoje.
\newblock Comir: Contrastive multimodal image representation for registration.
\newblock \emph{Advances in neural information processing systems},
  33:\penalty0 18433--18444, 2020.

\bibitem[Poole et~al.(2019)Poole, Ozair, Van Den~Oord, Alemi, and
  Tucker]{poole2019bounds}
Ben Poole, Sherjil Ozair, Aaron Van Den~Oord, Alex Alemi, and George Tucker.
\newblock On variational bounds of mutual information.
\newblock In \emph{International conference on machine learning}, pages
  5171--5180. PMLR, 2019.

\bibitem[Radford et~al.(2021)Radford, Kim, Hallacy, Ramesh, Goh, Agarwal,
  Sastry, Askell, Mishkin, Clark, et~al.]{radford2021clip}
Alec Radford, Jong~Wook Kim, Chris Hallacy, Aditya Ramesh, Gabriel Goh,
  Sandhini Agarwal, Girish Sastry, Amanda Askell, Pamela Mishkin, Jack Clark,
  et~al.
\newblock Learning transferable visual models from natural language
  supervision.
\newblock In \emph{International conference on machine learning}, pages
  8748--8763. PmLR, 2021.

\bibitem[Reid and Williamson(2010)]{reid2010composite}
Mark~D Reid and Robert~C Williamson.
\newblock Composite binary losses.
\newblock \emph{The Journal of Machine Learning Research}, 11:\penalty0
  2387--2422, 2010.

\bibitem[Rhodes et~al.(2020)Rhodes, Xu, and Gutmann]{rhodes2020telescoping}
Benjamin Rhodes, Kai Xu, and Michael Gutmann.
\newblock Telescoping density-ratio estimation.
\newblock \emph{Advances in neural information processing systems},
  33:\penalty0 4905--4916, 2020.

\bibitem[Rivaz et~al.(2013)Rivaz, Karimaghaloo, Fonov, and
  Collins]{rivaz2014ccmi}
Hassan Rivaz, Zahra Karimaghaloo, Vladimir~S Fonov, and D~Louis Collins.
\newblock Nonrigid registration of ultrasound and mri using contextual
  conditioned mutual information.
\newblock \emph{IEEE transactions on medical imaging}, 33\penalty0
  (3):\penalty0 708--725, 2013.

\bibitem[Roche et~al.(1998)Roche, Malandain, Pennec, and Ayache]{roche1998cr}
Alexis Roche, Gr{\'e}goire Malandain, Xavier Pennec, and Nicholas Ayache.
\newblock The correlation ratio as a new similarity measure for multimodal
  image registration.
\newblock In \emph{International Conference on Medical Image Computing and
  Computer-Assisted Intervention}, pages 1115--1124. Springer, 1998.

\bibitem[Ronchetti et~al.(2023)Ronchetti, Wein, Navab, Zettinig, and
  Prevost]{ronchetti2023disa}
Matteo Ronchetti, Wolfgang Wein, Nassir Navab, Oliver Zettinig, and Raphael
  Prevost.
\newblock Disa: Differentiable similarity approximation for universal
  multimodal registration.
\newblock In \emph{International Conference on Medical Image Computing and
  Computer-Assisted Intervention}, pages 761--770. Springer, 2023.

\bibitem[Ronneberger et~al.(2015)Ronneberger, Fischer, and
  Brox]{ronneberger2015unet}
Olaf Ronneberger, Philipp Fischer, and Thomas Brox.
\newblock U-net: Convolutional networks for biomedical image segmentation.
\newblock In \emph{International Conference on Medical image computing and
  computer-assisted intervention}, pages 234--241. Springer, 2015.

\bibitem[Russakoff et~al.(2004)Russakoff, Tomasi, Rohlfing, and
  Maurer~Jr]{russakoff2004regionalmi}
Daniel~B Russakoff, Carlo Tomasi, Torsten Rohlfing, and Calvin~R Maurer~Jr.
\newblock Image similarity using mutual information of regions.
\newblock In \emph{European conference on computer vision}, pages 596--607.
  Springer, 2004.

\bibitem[Siebert et~al.(2024)Siebert, Gro{\ss}br{\"o}hmer, Hansen, and
  Heinrich]{siebert2024convexadam}
Hanna Siebert, Christoph Gro{\ss}br{\"o}hmer, Lasse Hansen, and Mattias~P
  Heinrich.
\newblock Convexadam: Self-configuring dual-optimization-based 3d multitask
  medical image registration.
\newblock \emph{IEEE Transactions on Medical Imaging}, 44\penalty0
  (2):\penalty0 738--748, 2024.

\bibitem[Simonovsky et~al.(2016)Simonovsky, Guti{\'e}rrez-Becker, Mateus,
  Navab, and Komodakis]{simonovsky2016deepmetric}
Martin Simonovsky, Benjam{\'\i}n Guti{\'e}rrez-Becker, Diana Mateus, Nassir
  Navab, and Nikos Komodakis.
\newblock A deep metric for multimodal registration.
\newblock In \emph{International conference on medical image computing and
  computer-assisted intervention}, pages 10--18. Springer, 2016.

\bibitem[Snaauw et~al.(2022)Snaauw, Sasdelli, Maicas, Lau, Verjans, Jenkinson,
  and Carneiro]{snaauw2022mine}
Gerard Snaauw, Michele Sasdelli, Gabriel Maicas, Stephan Lau, Johan Verjans,
  Mark Jenkinson, and Gustavo Carneiro.
\newblock Mutual information neural estimation for unsupervised multi-modal
  registration of brain images.
\newblock In \emph{2022 44th Annual International Conference of the IEEE
  Engineering in Medicine \& Biology Society (EMBC)}, pages 3510--3513. IEEE,
  2022.

\bibitem[Song and Ermon(2019)]{song2020limitations}
Jiaming Song and Stefano Ermon.
\newblock Understanding the limitations of variational mutual information
  estimators.
\newblock \emph{arXiv preprint arXiv:1910.06222}, 2019.

\bibitem[Studholme et~al.(1999)Studholme, Hill, and Hawkes]{studholme1999nmi}
C.~Studholme, D.L.G. Hill, and D.J. Hawkes.
\newblock An overlap invariant entropy measure of 3d medical image alignment.
\newblock \emph{Pattern Recognition}, 32\penalty0 (1):\penalty0 71--86, 1999.
\newblock ISSN 0031-3203.
\newblock \doi{https://doi.org/10.1016/S0031-3203(98)00091-0}.

\bibitem[Taha et~al.(2023)Taha, Gilmore, Abbass, Kai, Kuehn, Demarco, Gupta,
  Zajner, Cao, Chevalier, et~al.]{taha2023magnetic}
Alaa Taha, Greydon Gilmore, Mohamad Abbass, Jason Kai, Tristan Kuehn, John
  Demarco, Geetika Gupta, Chris Zajner, Daniel Cao, Ryan Chevalier, et~al.
\newblock Magnetic resonance imaging datasets with anatomical fiducials for
  quality control and registration.
\newblock \emph{Scientific Data}, 10\penalty0 (1):\penalty0 449, 2023.

\bibitem[Tsai et~al.(2020)Tsai, Zhao, Yamada, Morency, and
  Salakhutdinov]{tsai2020pointwise}
Yao-Hung~Hubert Tsai, Han Zhao, Makoto Yamada, Louis-Philippe Morency, and
  Russ~R Salakhutdinov.
\newblock Neural methods for point-wise dependency estimation.
\newblock \emph{Advances in Neural Information Processing Systems},
  33:\penalty0 62--72, 2020.

\bibitem[Tschannen et~al.(2025)Tschannen, Gritsenko, Wang, Naeem,
  Alabdulmohsin, Parthasarathy, Evans, Beyer, Xia, Mustafa,
  et~al.]{tschannen2025siglip2}
Michael Tschannen, Alexey Gritsenko, Xiao Wang, Muhammad~Ferjad Naeem, Ibrahim
  Alabdulmohsin, Nikhil Parthasarathy, Talfan Evans, Lucas Beyer, Ye~Xia, Basil
  Mustafa, et~al.
\newblock Siglip 2: Multilingual vision-language encoders with improved
  semantic understanding, localization, and dense features.
\newblock \emph{arXiv preprint arXiv:2502.14786}, 2025.

\bibitem[Tustison et~al.(2021)Tustison, Cook, Holbrook, Johnson, Muschelli,
  Devenyi, Duda, Das, Cullen, Gillen, Yassa, Stone, Gee, and
  Avants]{tustison2020antsx}
Nicholas~J. Tustison, Philip~A. Cook, Andrew~J. Holbrook, Hans~J. Johnson, John
  Muschelli, Gabriel~A. Devenyi, Jeffrey~T. Duda, Sandhitsu~R. Das, Nicholas~C.
  Cullen, Daniel~L. Gillen, Michael~A. Yassa, James~R. Stone, James~C. Gee, and
  Brian~B. Avants.
\newblock The {ANTsX} ecosystem for quantitative biological and medical
  imaging.
\newblock \emph{Scientific Reports}, 11:\penalty0 9068, 2021.
\newblock \doi{10.1038/s41598-021-87564-6}.

\bibitem[Uchiyama et~al.(2026)Uchiyama, Yanagi, Taniguchi, Takashiro, Suzuki,
  Kataoka, Iwasawa, and Matsuo]{uchiyama2026clip}
Fumiya Uchiyama, Rintaro Yanagi, Shohei Taniguchi, Shota Takashiro, Masahiro
  Suzuki, Hirokatsu Kataoka, Yusuke Iwasawa, and Yutaka Matsuo.
\newblock Clip-like model as a foundational density ratio estimator.
\newblock In \emph{Proceedings of the IEEE/CVF Conference on Computer Vision
  and Pattern Recognition}, pages 15784--15793, 2026.

\bibitem[Valabregue et~al.(2026)Valabregue, Khemir, Badinet, Rousseau, Auzias,
  and Dorent]{valabregue2026siam}
Romain Valabregue, Ines Khemir, Eric Badinet, Fran{\c{c}}ois Rousseau,
  Guillaume Auzias, and Reuben Dorent.
\newblock Siam: Head and brain mri segmentation from few high-quality templates
  via synthetic training.
\newblock \emph{arXiv preprint arXiv:2605.02737}, 2026.

\bibitem[Viola and Wells~III(1997)]{viola1997alignment}
Paul Viola and William~M Wells~III.
\newblock Alignment by maximization of mutual information.
\newblock \emph{International journal of computer vision}, 24\penalty0
  (2):\penalty0 137--154, 1997.

\bibitem[Wein et~al.(2013)Wein, Ladikos, Fuerst, Shah, Sharma, and
  Navab]{wein2013lc2}
Wolfgang Wein, Alexander Ladikos, Bernhard Fuerst, Amit Shah, Kanishka Sharma,
  and Nassir Navab.
\newblock Global registration of ultrasound to mri using the lc2 metric for
  enabling neurosurgical guidance.
\newblock In Kensaku Mori, Ichiro Sakuma, Yoshinobu Sato, Christian Barillot,
  and Nassir Navab, editors, \emph{Medical Image Computing and
  Computer-Assisted Intervention -- MICCAI 2013}, pages 34--41, Berlin,
  Heidelberg, 2013. Springer Berlin Heidelberg.

\bibitem[Xiao et~al.(2017)Xiao, Fortin, Unsg{\aa}rd, Rivaz, and
  Reinertsen]{xiao2017resect}
Yiming Xiao, Maryse Fortin, Geirmund Unsg{\aa}rd, Hassan Rivaz, and Ingerid
  Reinertsen.
\newblock Re trospective evaluation of cerebral tumors (resect): A clinical
  database of pre-operative mri and intra-operative ultrasound in low-grade
  glioma surgeries.
\newblock \emph{Medical physics}, 44\penalty0 (7):\penalty0 3875--3882, 2017.

\bibitem[Xiao et~al.(2019)Xiao, Rivaz, Chabanas, Fortin, Machado, Ou, Heinrich,
  Schnabel, Zhong, Maier, et~al.]{xiao2020curious}
Yiming Xiao, Hassan Rivaz, Matthieu Chabanas, Maryse Fortin, Ines Machado,
  Yangming Ou, Mattias~P Heinrich, Julia~A Schnabel, Xia Zhong, Andreas Maier,
  et~al.
\newblock Evaluation of mri to ultrasound registration methods for brain shift
  correction: the curious2018 challenge.
\newblock \emph{IEEE transactions on medical imaging}, 39\penalty0
  (3):\penalty0 777--786, 2019.

\bibitem[Zhai et~al.(2023)Zhai, Mustafa, Kolesnikov, and Beyer]{zhai2023siglip}
Xiaohua Zhai, Basil Mustafa, Alexander Kolesnikov, and Lucas Beyer.
\newblock Sigmoid loss for language image pre-training.
\newblock In \emph{Proceedings of the IEEE/CVF International Conference on
  Computer Vision (ICCV)}, pages 11975--11986, October 2023.

\end{thebibliography}

\appendix
\crefalias{section}{appendix}
\crefalias{subsection}{appendix}
\crefalias{subsubsection}{appendix}
\crefalias{figure}{appendixfigure}
\crefalias{table}{appendixtable}
\section{Proofs}
\label{app:proofs}

\restateIdentification*
\begin{proof}
Each matched pair $(u_i, v_i)$ is a draw from $p_{UV}$. For $i \neq j$, $u_i$ and
$v_j$ belong to independent pairs, so $(u_i, v_j)$ is a draw from $p_U \otimes p_V$. Group
\cref{eq:siglip_loss} into its $B$ diagonal and $B(B-1)$ off-diagonal terms
and divide by $B$:
$\mathcal{L}_{\mathrm{SigLIP}}/B
= \tfrac{1}{B}\bigl[\tfrac{1}{B}\sum_i -\log\sigma(s_{ii})\bigr]
+ \tfrac{B-1}{B}\bigl[\tfrac{1}{B(B-1)}\sum_{i\neq j} -\log(1-\sigma(s_{ij}))\bigr]$.
The diagonal average is therefore unbiased for
$\mathbb{E}_{p_{UV}}[-\log\sigma(s)]$ and the off-diagonal average for
$\mathbb{E}_{p_U \otimes p_V}[-\log(1-\sigma(s))]$. Their weights are $1/B$ and $(B-1)/B$,
which is \cref{eq:pop_risk} at $\pi = 1/B$. The general case follows by
substituting the stated weights.
\end{proof}

\restateBayesScore*
\begin{proof}
Conditioning \cref{eq:pop_risk} on $(U,V)$ and writing
$\eta = \mathrm{d}(\pi p_{UV})/\mathrm{d}m_\pi = \mathbb{P}(Z{=}1 \mid U,V)$,
\begin{equation}
    \mathcal{L}_\pi(s) = \mathop{\mathbb{E}}_{m_\pi}\!\Bigl[
      -\eta \log \sigma(s) - (1-\eta)\log\bigl(1-\sigma(s)\bigr) \Bigr],
    \label{eq:cond_risk}
\end{equation}
whose integrand is, for each fixed $(u,v)$, the cross-entropy between
$\mathcal{B}(\eta)$ and $\mathcal{B}(\sigma(s))$. By Gibbs' inequality it is
minimized uniquely at $\sigma(s) = \eta$, and the minimization is pointwise, so
$\sigma(s^\star_\pi) = \eta$ $m_\pi$-a.e. Applying the logit and Bayes' rule,
$s^\star_\pi = \log\frac{\eta}{1-\eta}
= \log\frac{\pi\,\mathrm{d}p_{UV}}{(1-\pi)\,\mathrm{d}p_U \otimes p_V}
= \mathrm{PMI} + \log\frac{\pi}{1-\pi}$.
\end{proof}

\restateExcessRisk*
\begin{proof}
By \cref{eq:cond_risk}, $\Delta_\pi(s) = \mathbb{E}_{m_\pi}\bigl[
D_{\mathrm{KL}}(\mathcal{B}(\eta) \,\|\, \mathcal{B}(\sigma(s)))\bigr]$, since
subtracting the risk at $\sigma(s) = \eta$ replaces each cross-entropy by the
corresponding KL divergence. Parameterizing the Bernoulli family by its natural
parameter, with log-partition $A$ and mean $A' = \sigma$, the KL divergence
between members with logits $\theta_1,\theta_2$ is the Bregman divergence
$A(\theta_2) - A(\theta_1) - (\theta_2-\theta_1)A'(\theta_1)$; taking
$\theta_1 = s^\star_\pi$, $\theta_2 = s$ gives the first equality. Taylor's
theorem with Lagrange remainder and $A'' = \sigma'$ gives the second. For
\cref{eq:two_sided}, $\sigma'(\xi) = \sigma(\xi)(1-\sigma(\xi)) \leq 1/4$ always,
and $\sigma'(\xi) \geq c_M$ whenever $\xi \in [-M,M]$, which holds because $\xi$
lies between $s^\star_\pi$ and $s$.
\end{proof}

\restateErrorJoint*
\begin{proof}
$m_\pi \geq \pi p_{UV}$, hence $\mathrm{d}p_{UV}/\mathrm{d}m_\pi \leq 1/\pi$ and
$\mathbb{E}_{p_{UV}}[\varepsilon^2] \leq \pi^{-1}\mathbb{E}_{m_\pi}[\varepsilon^2]$;
apply the left inequality of \cref{eq:two_sided}.
\end{proof}

\section{Implementation details}
\label{app:implementation}

\subsection{Synthetic training data}
\label{app:data-pipeline}

\paragraph{Synthetic dataset.}

We aim at an estimator that handles arbitrary medical image
modalities. A recent line of work shows models trained on synthetic,
domain-randomized data transfer well to real modalities
\citep{hoffmann2022synthmorph,billot2023synthseg,
dey2024anystar,dey2025anatomix,valabregue2026siam}.  The core idea is to
generate samples by starting with anatomical segmentation maps or fully
randomized templates, assigning random intensity ranges per segmentation class
and per image, and applying strong appearance augmentations.  For discriminative
approaches, perfectly aligned image pairs are created by sharing the same
segmentation template but assigning different contrast models per image.
We follow \citet{valabregue2026siam}, generating all training data from just
five brain segmentation maps.  We generate 1,337 paired volumes in total and
split them into 1,134 training pairs and 203 hold-out pairs for testing during
development.  We orient all volumes to a common coordinate system and scale
their intensities to $[0,1]$.

\paragraph{Batch construction.}

Although our fully convolutional architecture supports whole images, we train it
on local patches that match each variant's receptive field size to increase the
data diversity per batch. Each batch is constructed from multiple image pairs,
each contributing multiple local patch pairs. For each image pair, we
independently sample one isotropic voxel spacing uniformly between $1.5$ and
$3.0$ mm . We choose this range to ensure that
patches still contain heterogeneous intensities at the lower end while remaining
visually abstract to prevent overfitting brain structure at the higher end
.  Within each image pair, patches are drawn from a
randomly offset grid to guarantee all positive patch pairs are perfectly aligned
and all formed negatives share zero spatial overlap. We sample the patches as
spatially connected groups from the grid to promote sampling pairs from visually
similar areas, resulting in harder negatives. All crops lie fully inside the
resampled volumes. Since the number of local patches constructable from one
image pair varies with image size, voxel spacing, and grid placement, we
construct our batches by drawing a variable number of image pairs without
replacement and limit the maximum number of patches drawn from one image to 16.

\paragraph{Augmentation.}

We apply the same spatial transformations to both elements of a patch pair,
preserving their correspondence. Axis flips, a random right-angle rotation, and
an affine transformation with rotations up to $\pm30^\circ$, shear coefficients
up to $\pm0.15$, translations up to $\pm5$ voxels, and scale factors between
$0.75$ and $1.25$ along each axis are each applied independently with
probability 0.5. The affine transformation and crop are evaluated lazily
together, so the warp can use surrounding volume content and does not generally
create zero borders. Only locations outside the volume are filled with zeros.
These augmentations can occasionally introduce small overlapping regions between
patch pairs or produce effective voxel spacings outside our defined range, which
we deliberately accept as minor training noise to simplify our data pipeline
.  Finally, we independently
augment the patches of each pair using zero-mean Gaussian noise with
$\sigma\sim\mathcal{U}(0,0.1)$, Gaussian smoothing with a per-axis
$\sigma\sim\mathcal{U}(0.25,1.5)$ voxels, and a third-degree smooth bias field
with coefficients sampled from $\mathcal{U}(-0.1,0.1)$, each with probability
0.5.

\paragraph{Field-of-view masking.}

In density-ratio estimation, trivially separable joint and product of marginals
distributions can result in strong classifiers that still yield poor estimates
\citep{rhodes2020telescoping}.  Especially at higher voxel spacings, many of our
training patches fall on the border of anatomical structure and background. In
those cases, the foreground silhouette can act as a shortcut for identifying
correspondence, making classification trivial.  To break this shortcut, with
probability 0.7, we apply independent field-of-view masks to patches from a
pair. Each mask retains only the interior of a randomly oriented, smoothly deformed
ellipsoid.  We sample masks in normalized patch
coordinates $x\in[-1,1]^3$.  The rotation $Q=[n,t_1,t_2]$, sampled uniformly
from $\mathrm{SO}(3)$, gives the ellipsoid's principal-axis frame: $n$ is its
normal direction and $t_1,t_2$ span its tangent plane. The radius $r_n$ controls
the ellipsoid extent along $n$, while $r_{t,1}$ and $r_{t,2}$ control its extent
along the tangent axes.  We sample these radii using the bounded power-uniform
distribution $\mathcal{P}(\ell,h,\gamma) = \ell+(h-\ell)U^\gamma$ for
$U\sim\mathcal{U}(0,1)$. The radii are sampled as
\begin{equation}
    r_n \sim \mathcal{P}(r_n^{\min},r_n^{\max},\gamma_r),
    \qquad
    r_{t,1},r_{t,2} \overset{\mathrm{iid}}{\sim}
    \mathcal{P}(r_t^{\min},r_t^{\max},\gamma_r).
    \label{eq:mask_radii}
\end{equation}
To couple ellipsoid size to where its surface crosses the patch, we first
summarize its size by the normalized mean radius $\bar r\in[0,1]$:
\begin{equation}
    \bar r \triangleq \frac{1}{3}\left(
        \frac{r_n-r_n^{\min}}{r_n^{\max}-r_n^{\min}}
        + \sum_{j=1}^{2}
        \frac{r_{t,j}-r_t^{\min}}{r_t^{\max}-r_t^{\min}}
    \right).
    \label{eq:mask_normalized_radius}
\end{equation}
We then construct the anchor $a$, the point inside the patch at which the
ellipsoid surface will intersect the normal. The vector $n/\lVert
n\rVert_\infty$ reaches the patch boundary along the normal direction, and the
anchor fraction $\lambda$ sets how far along this ray $a$ lies. We construct
$\lambda$ to be positively coupled with the ellipsoid size. This places the
low-curvature surface of large ellipsoids near the patch boundary, where it
resembles a smooth cutting plane, and the surface of small ellipsoids closer to
the patch center to produce rounder regions that can intersect several patch
faces. Specifically,
\begin{equation}
\begin{gathered}
    \lambda \triangleq \lambda_{\min}
    +(\lambda_{\max}-\lambda_{\min})
    \left(\kappa\bar r+(1-\kappa)U_a^{\gamma_a}\right),
    \qquad U_a\sim\mathcal{U}(0,1), \\
    a \triangleq \lambda\frac{n}{\lVert n\rVert_\infty}.
    \label{eq:mask_anchor}
\end{gathered}
\end{equation}
To simulate realistic silhouettes, we apply strong non-linear deformations to
the ellipsoid. The vector $\psi(x)$ contains quadratic and cubic monomials of
the normalized coordinate $x$ and provides a smooth spatial basis for our
deformation:
\begin{equation}
\begin{split}
    \psi(x) \triangleq (&x_1^2,x_2^2,x_3^2,x_1x_2,x_1x_3,x_2x_3,
    x_1^3,x_2^3,x_3^3,\\
    &x_1^2x_2,x_1^2x_3,x_2^2x_1,x_2^2x_3,x_3^2x_1,x_3^2x_2,
    x_1x_2x_3)^\top .
    \label{eq:mask_deformation_basis}
\end{split}
\end{equation}
We sample smooth displacement fields $d(x)$ of varying strengths as:
\begin{equation}
    A\sim\mathcal{P}(A_{\min},A_{\max},\gamma_d),
    \qquad G_{kj}\overset{\mathrm{iid}}{\sim}\mathcal{N}(0,1),
    \qquad d(x) \triangleq A\frac{G^\top\psi(x)}{\lVert G\rVert_{\mathrm{F}}}.
    \label{eq:mask_deformation}
\end{equation}
We define the ellipsoid center $c$ such that the deformed surface passes through
the anchor $a$:
\begin{equation}
    c \triangleq a+d(a)-r_n n .
    \label{eq:mask_center}
\end{equation}
Finally, we apply our mask by retaining all voxels contained in the ellipsoid:
\begin{equation}
    M(x) \triangleq \mathbf{1}\!\left[
        \sum_{j=1}^{3}
        \left(\frac{[Q^\top(x+d(x)-c)]_j}{r_j}\right)^2 \leq 1
    \right].
    \label{eq:field_of_view_mask}
\end{equation}
We heuristically tune masking parameters to produce smooth, moderately deformed
cutting planes and corners and set $(r_n^{\min},r_n^{\max})=(1.25,8)$,
$(r_t^{\min},r_t^{\max})=(0.75,8)$, $\gamma_r=0.7$,
$(\lambda_{\min},\lambda_{\max})=(0.2,0.95)$, $\kappa=0.65$, $\gamma_a=0.6$,
$(A_{\min},A_{\max})=(0.15,3)$, and $\gamma_d=1.5$. We reject and resample mask
pairs whose intersection retains less than 25\% of the patch voxels.

\subsection{Shared, fully convolutional 3D encoder.}
\label{app:model-training}

\paragraph{Encoder architecture.}

We use fully convolutional 3D encoders in the form of a residual
backbone~\citep{he2016resnet} with four stages with channel widths $(d_1, d_2,
d_3, d_4)$ consisting of two residual blocks each, and a final embedding
projection head.  Each backbone block has two convolutions: the first followed
by a ReLU, and the second followed by the residual addition and a ReLU, totaling
$8$ blocks and $16$ convolutions and ReLU applications for the backbone.
Convolutions use unit stride, unit dilation, no padding, and no bias. Each skip
connection is center-cropped to match the valid convolutions and uses a
bias-free pointwise projection when its channel width changes. We use no
pooling, spatial downsampling, or spatial normalization. A pointwise embedding
head with bias maps the backbone output to the final embeddings of size
$d_{\mathrm{emb}}$, which we $L_2$-normalize.  All residual projections and the
final embedding head are realized using $1\times1\times1$ convolutions.

Let $R$ denote the side length of the encoder's cubic receptive field. Each
encoder accepts inputs with spatial dimensions $(x,y,z) \in \mathbb{N}_{\ge
R}^3$ and produces a dense embedding field of shape
$(x-R+1,y-R+1,z-R+1,d_{\mathrm{emb}})$, with one embedding computed from each
valid $R\times R\times R$ input window. For isotropic convolution kernel sizes
$(k_{b,1},k_{b,2})$ in block $b$, $R=1+\sum_{b=1}^{8}[(k_{b,1}-1)+(k_{b,2}-1)]$.
We apply the same kernel sizes $(k_{1,1}, k_{1,2}); (k_{2,1}, k_{2,2})$ to each
backbone stage to construct encoder variants with target $R$s.
\Cref{tab:sigmi-variants} shows our SigMI variants.

We deliberately use small receptive fields: smaller patches are
geometrically simpler, which gives harder negatives during training and a
smaller geometric domain-gap between synthetic training and real test images.
Consequently, unlike networks trained on large synthetic
volumes~\citep{hoffmann2022synthmorph, billot2023synthseg, dey2025anatomix},
SigMI only requires synthetic data to be realistic at the patch scale.

\begin{table}[ht]
  \caption{\textbf{SigMI variants for medical image registration.}
  Kernel sizes give the side lengths of the two convolutions in the first and
  second block of each stage. Parameter counts include the final embedding
  projection and the learned scale $t$ and bias $b$.}
  \label{tab:sigmi-variants}
  \centering
  \setlength{\tabcolsep}{12pt}
  \begin{tabular}{@{}lccc@{}}
    \toprule
     & SigMI-R9 & SigMI-R17 & SigMI-R33 \\
    \midrule
    Receptive field $R$ & $9$ & $17$ & $33$ \\
    Kernel sizes & $(3,1);(1,1)$ & $(3,1);(3,1)$ & $(3,3);(3,3)$ \\
    Stage widths & $(16,32,64,128)$ & $(16,32,64,128)$ & $(16,32,64,128)$ \\
    Parameters & 383,298 & 949,058 & 2,080,578 \\
    \midrule
    Scale $t$ (nats) & $8.459$ & $12.777$ & $14.692$ \\
    Bias $b$ (nats) & $-5.780$ & $-6.653$ & $-7.537$ \\
    Class prior $\pi$ & $1/32$ & $1/32$ & $1/32$ \\
    Prior correction (nats) & $3.434$ & $3.434$ & $3.434$ \\
    Range center $\tilde b$ (nats) & $-2.346$ & $-3.219$ & $-4.103$ \\
    PMI range (nats) & $[-10.806,\,6.113]$ & $[-15.996,\,9.558]$ & $[-18.796,\,10.589]$ \\
    \bottomrule
  \end{tabular}
\end{table}

\paragraph{Image registration loss.}

For image registration, we first compute valid embedding fields for both images. At
test time, we parameterize the last encoder block's second convolution's stride
$s$, which is equal to computing the dense embedding grid ($s=1$) and
subsampling to every $s$th embedding along all dimensions. Setting higher $s$
reduces computation and memory requirements at the cost of slightly worse
similarity estimates. We use \cref{eq:pmi_dot} to obtain a field of PMI
estimates, whose negative mean defines our image-wise registration loss.

Let $I$ and $J$ denote the two images, and let $m_I$ and $m_J$ be their binary
region-of-interest masks with matching spatial dimensions. When no masks are
provided, both masks are identically one. Let $\Omega^{(s)}$ be the set of valid
voxel centers retained at stride $s$. Writing $N_{I,J}^{(s)} \triangleq
\sum_{\mathbf{x}\in\Omega^{(s)}} m_I(\mathbf{x})m_J(\mathbf{x})$ for the number
of jointly valid centers, we define

\begin{equation}
    \mathcal{L}_{\mathrm{SigMI}}(I,J,m_I,m_J;s)
    \;=\; -\frac{1}{N_{I,J}^{(s)}}
        \sum_{\mathbf{x}\in\Omega^{(s)}}
        m_I(\mathbf{x})\,m_J(\mathbf{x})\,
        \widehat{\mathrm{PMI}}_{I,J}(\mathbf{x}),
    \label{eq:sigmi_registration_loss}
\end{equation}
where $\widehat{\mathrm{PMI}}_{I,J}(\mathbf{x})$ is the local PMI estimate at
center $\mathbf{x}$.

\paragraph{Training.}

We train with batches of $B=32$ corresponding patch pairs and use all
within-batch mismatches, giving $\pi = 1 / 32$. We accumulate gradients over
four independent batches before each parameter update.  We initialize
convolutional weights with Kaiming-normal initialization. The scale is
initialized to $t=10$ and optimized in log space to keep it positive.  The model
bias is initialized to $b=-\log(B-1)=-\log 31$ .
We jointly optimize the encoder, scale, and bias for 100,000 steps using Adam
with an initial learning rate of $10^{-4}$ and weight decay $10^{-5}$ applied to
all parameters except $t$ and $b$ . We decay the
learning rate to $10^{-6}$ with a cosine schedule and use the final checkpoint
for inference.

\section{Experiment details}
\label{app:setup}

\subsection{PMI estimation}
\label{app:pmi_estimation}

\paragraph{Estimators.}

We perform our experiments on the BMI v2 \citep{czyz2025pmiprofiles} Bend and
Mix Model tasks with the following estimators: \emph{NWJ} \citep{nguyen2010nwj}
is a neural estimator trained to maximize $\mathbb
E_{p_{UV}}[f_\theta(u,v)]-\mathbb E_{p_Up_V}[\exp(f_\theta(u,v)-1)]$, applying
an exponential penalty to samples of the product of marginals. At test time,
assuming an optimal critic, pairwise PMI estimates can be obtained as
$\widehat{\operatorname{PMI}}_\mathrm{NWJ}(u,v)=f_\theta(u,v)-1$. Mutual
information estimates are obtained by correcting the critic's normalization:
$\widehat I(U;V) = \frac{1}{N}\sum_{i=1}^{N} f_\theta(u_i,v_i) -
\frac{1}{N(N-1)} \sum_{i\ne j}\exp\!\bigl(f_\theta(u_i,v_j)-1\bigr).$ We
implement NWJ following BMI's baseline implementation and training recipe.
\emph{InfoNCE} \citep{oord2019infonce} learns a critic by maximizing the joint
partner's score relative to other marginal samples. At test time, PMI estimates
can be computed by normalizing the critic's score with respect to scores it
assigns to unpaired samples constructed using a reference set $\mathcal R$:
$\widehat{\operatorname{PMI}}_{\mathrm{NCE}}(u_i,v_i)
=f_\theta(u_i,v_i)-\log\!\left[\frac{1}{|\mathcal R|}\sum_{v'\in\mathcal R} \exp
f_\theta(u_i,v')\right]$. MI estimates are obtained by taking their expectation
over the joint. We implement the InfoNCE critic using separate MLP encoders for
$U$ and $V$. Each encoder has two hidden layers with 8 and 32 channels and ReLU
activations, followed by a projection to an 8-dimensional representation. This
architecture is fixed across tasks. We normalize the embeddings to unit length
and compute $f_\theta(u,v)$ as their dot product multiplied by a learned
positive temperature, initialized to 10. We use a learning rate of 0.01 and an
early stopping patience of 8 checks, but retain BMI's remaining training
parameters and InfoNCE objective. \emph{SigLIP} uses the same encoder-based
architecture as InfoNCE, but computes its score with a learned bias as shown in
\cref{eq:score} and is trained with sigmoid loss. It is not a calibrated PMI
estimator and its scores are offset by $\log(B - 1)$. \emph{SigMI} is our
estimator that yields calibrated PMI and MI estimates. It uses the same trained
encoder and affine weights as SigLIP, but computes scores using the bias
correction shown in \cref{eq:estimator}.

\paragraph{Bend and Mix Model tasks.}

We follow BMI's released setup and draw 5,000 joint pairs for each task, which
we split into 2,500 training and 2,500 test samples. In addition to BMI's
reported ground-truth MI and estimated MI, we report $L_1$ errors for PMI
estimates. All experiments are repeated with 10 random seeds and we report their
mean metrics. Results for the 13 Bend and Mix Model tasks are shown in
\cref{tab:bmi_geometric,tab:bmi_concentric,tab:bmi_inliers}.

\begin{table}[t]
\caption{\textbf{Geometric BMI v2 tasks.} Entries show mean (standard deviation) across ten experiment seeds at $B=256$. Bold means indicate the closest MI estimate to ground truth or the lowest sample-wise PMI $L_1$ error. GT MI denotes ground-truth mutual information, MI its estimate, and $L_1$ the sample-wise PMI estimation error. All values are in nats.}
\label{tab:bmi_geometric}
\centering
\setlength{\tabcolsep}{3pt}
\begin{tabular*}{\linewidth}{@{\extracolsep{\fill}}llr@{\hspace{.3em}\extracolsep{0pt}}l@{\extracolsep{\fill}}r@{\hspace{.3em}\extracolsep{0pt}}l@{\extracolsep{\fill}}r@{\hspace{.3em}\extracolsep{0pt}}l@{\extracolsep{\fill}}r@{\hspace{.3em}\extracolsep{0pt}}l@{\extracolsep{\fill}}@{}}
\toprule
Metric & Estimator & \multicolumn{2}{c}{X} & \multicolumn{2}{c}{AI} & \multicolumn{2}{c}{Waves} & \multicolumn{2}{c}{Galaxy} \\
\midrule
\multicolumn{2}{@{}l}{GT MI} & $0.409$ &  & $0.778$ &  & $1.308$ &  & $0.493$ &  \\
\midrule
\multirow{4}{*}{MI} & NWJ & $0.372$ & $(0.012)$ & $0.512$ & $(0.095)$ & $0.132$ & $(0.077)$ & $0.262$ & $(0.068)$ \\
 & InfoNCE & $\mathbf{0.399}$ & $(0.013)$ & $0.728$ & $(0.020)$ & $\mathbf{0.753}$ & $(0.104)$ & $\mathbf{0.418}$ & $(0.016)$ \\
 & SigLIP & $-5.154$ & $(0.021)$ & $-4.812$ & $(0.055)$ & $-4.856$ & $(0.098)$ & $-5.131$ & $(0.031)$ \\
\cmidrule(lr){2-10}
 & SigMI & $0.387$ & $(0.021)$ & $\mathbf{0.729}$ & $(0.055)$ & $0.686$ & $(0.098)$ & $0.411$ & $(0.031)$ \\
\midrule
\multirow{4}{*}{$L_1$} & NWJ & $0.174$ & $(0.021)$ & $0.474$ & $(0.096)$ & $1.234$ & $(0.089)$ & $0.389$ & $(0.075)$ \\
 & InfoNCE & $\mathbf{0.089}$ & $(0.011)$ & $\mathbf{0.197}$ & $(0.014)$ & $\mathbf{0.654}$ & $(0.092)$ & $\mathbf{0.212}$ & $(0.018)$ \\
 & SigLIP & $5.564$ & $(0.024)$ & $5.590$ & $(0.047)$ & $6.160$ & $(0.101)$ & $5.625$ & $(0.031)$ \\
\cmidrule(lr){2-10}
 & SigMI & $0.106$ & $(0.011)$ & $0.209$ & $(0.014)$ & $0.740$ & $(0.075)$ & $0.234$ & $(0.021)$ \\
\bottomrule
\end{tabular*}
\end{table}

\begin{table}[t]
\caption{\textbf{Concentric BMI v2 tasks.} Entries show mean (standard deviation) across ten experiment seeds at $B=256$. Bold means indicate the closest MI estimate to ground truth or the lowest sample-wise PMI $L_1$ error. GT MI denotes ground-truth mutual information, MI its estimate, and $L_1$ the sample-wise PMI estimation error. All values are in nats.}
\label{tab:bmi_concentric}
\centering
\setlength{\tabcolsep}{3pt}
\begin{tabular*}{\linewidth}{@{\extracolsep{\fill}}l@{\hspace{5pt}}lr@{\hspace{.3em}\extracolsep{0pt}}l@{\extracolsep{\fill}}r@{\hspace{.3em}\extracolsep{0pt}}l@{\extracolsep{\fill}}r@{\hspace{.3em}\extracolsep{0pt}}l@{\extracolsep{\fill}}r@{\hspace{.3em}\extracolsep{0pt}}l@{\extracolsep{\fill}}r@{\hspace{.3em}\extracolsep{0pt}}l@{\extracolsep{\fill}}@{}}
\toprule
 &  & \multicolumn{4}{c}{3D} & \multicolumn{4}{c}{5D} & \multicolumn{2}{c}{25D} \\
\cmidrule(lr){3-6}\cmidrule(lr){7-10}\cmidrule(lr){11-12}
Metric & Estimator & \multicolumn{2}{c}{5 comp.} & \multicolumn{2}{c}{10 comp.} & \multicolumn{2}{c}{5 comp.} & \multicolumn{2}{c}{10 comp.} & \multicolumn{2}{c}{5 comp.} \\
\midrule
\multicolumn{2}{@{}l}{GT MI} & $0.456$ &  & $0.556$ &  & $0.626$ &  & $0.749$ &  & $1.190$ &  \\
\midrule
\multirow{4}{*}{MI} & NWJ & $0.376$ & $(0.021)$ & $0.447$ & $(0.024)$ & $0.475$ & $(0.084)$ & $0.552$ & $(0.082)$ & $0.506$ & $(0.192)$ \\
 & InfoNCE & $\mathbf{0.420}$ & $(0.011)$ & $\mathbf{0.516}$ & $(0.015)$ & $0.571$ & $(0.017)$ & $\mathbf{0.685}$ & $(0.014)$ & $0.572$ & $(0.037)$ \\
 & SigLIP & $-5.132$ & $(0.039)$ & $-5.030$ & $(0.032)$ & $-4.967$ & $(0.073)$ & $-4.860$ & $(0.053)$ & $-4.939$ & $(0.076)$ \\
\cmidrule(lr){2-12}
 & SigMI & $0.409$ & $(0.039)$ & $0.511$ & $(0.032)$ & $\mathbf{0.574}$ & $(0.073)$ & $0.681$ & $(0.053)$ & $\mathbf{0.603}$ & $(0.076)$ \\
\midrule
\multirow{4}{*}{$L_1$} & NWJ & $0.282$ & $(0.042)$ & $0.331$ & $(0.041)$ & $0.378$ & $(0.094)$ & $0.426$ & $(0.114)$ & $0.893$ & $(0.176)$ \\
 & InfoNCE & $\mathbf{0.168}$ & $(0.026)$ & $\mathbf{0.177}$ & $(0.011)$ & $\mathbf{0.213}$ & $(0.026)$ & $\mathbf{0.239}$ & $(0.026)$ & $0.791$ & $(0.034)$ \\
 & SigLIP & $5.585$ & $(0.038)$ & $5.586$ & $(0.033)$ & $5.593$ & $(0.070)$ & $5.612$ & $(0.049)$ & $6.127$ & $(0.076)$ \\
\cmidrule(lr){2-12}
 & SigMI & $0.168$ & $(0.020)$ & $0.185$ & $(0.012)$ & $0.227$ & $(0.028)$ & $0.242$ & $(0.019)$ & $\mathbf{0.764}$ & $(0.051)$ \\
\bottomrule
\end{tabular*}
\end{table}

\begin{table}[t]
\caption{\textbf{Inlier BMI v2 tasks.} Entries show mean (standard deviation) across ten experiment seeds at $B=256$. Bold means indicate the closest MI estimate to ground truth or the lowest sample-wise PMI $L_1$ error. GT MI denotes ground-truth mutual information, MI its estimate, and $L_1$ the sample-wise PMI estimation error. All values are in nats.}
\label{tab:bmi_inliers}
\centering
\setlength{\tabcolsep}{3pt}
\begin{tabular*}{\linewidth}{@{\extracolsep{\fill}}llr@{\hspace{.3em}\extracolsep{0pt}}l@{\extracolsep{\fill}}r@{\hspace{.3em}\extracolsep{0pt}}l@{\extracolsep{\fill}}r@{\hspace{.3em}\extracolsep{0pt}}l@{\extracolsep{\fill}}r@{\hspace{.3em}\extracolsep{0pt}}l@{\extracolsep{\fill}}@{}}
\toprule
 &  & \multicolumn{4}{c}{5D} & \multicolumn{4}{c}{25D} \\
\cmidrule(lr){3-6}\cmidrule(lr){7-10}
Metric & Estimator & \multicolumn{2}{c}{20\%} & \multicolumn{2}{c}{50\%} & \multicolumn{2}{c}{20\%} & \multicolumn{2}{c}{50\%} \\
\midrule
\multicolumn{2}{@{}l}{GT MI} & $0.633$ &  & $0.268$ &  & $0.634$ &  & $0.271$ &  \\
\midrule
\multirow{4}{*}{MI} & NWJ & $\mathbf{0.577}$ & $(0.025)$ & $\mathbf{0.215}$ & $(0.024)$ & $0.339$ & $(0.182)$ & $0.013$ & $(0.066)$ \\
 & InfoNCE & $0.518$ & $(0.024)$ & $0.150$ & $(0.020)$ & $0.309$ & $(0.058)$ & $-0.115$ & $(0.050)$ \\
 & SigLIP & $-5.035$ & $(0.041)$ & $-5.401$ & $(0.036)$ & $-5.181$ & $(0.060)$ & $-5.519$ & $(0.028)$ \\
\cmidrule(lr){2-10}
 & SigMI & $0.506$ & $(0.041)$ & $0.140$ & $(0.036)$ & $\mathbf{0.360}$ & $(0.060)$ & $\mathbf{0.022}$ & $(0.028)$ \\
\midrule
\multirow{4}{*}{$L_1$} & NWJ & $\mathbf{0.274}$ & $(0.010)$ & $\mathbf{0.251}$ & $(0.026)$ & $0.650$ & $(0.228)$ & $\mathbf{0.610}$ & $(0.094)$ \\
 & InfoNCE & $0.354$ & $(0.030)$ & $0.380$ & $(0.031)$ & $0.675$ & $(0.046)$ & $0.766$ & $(0.052)$ \\
 & SigLIP & $5.674$ & $(0.028)$ & $5.671$ & $(0.029)$ & $5.822$ & $(0.045)$ & $5.795$ & $(0.027)$ \\
\cmidrule(lr){2-10}
 & SigMI & $0.365$ & $(0.023)$ & $0.382$ & $(0.019)$ & $\mathbf{0.611}$ & $(0.044)$ & $0.611$ & $(0.038)$ \\
\bottomrule
\end{tabular*}
\end{table}

\paragraph{Reference set dependence.}

\begin{figure}[t!]
\centering
\includegraphics[width=\linewidth]{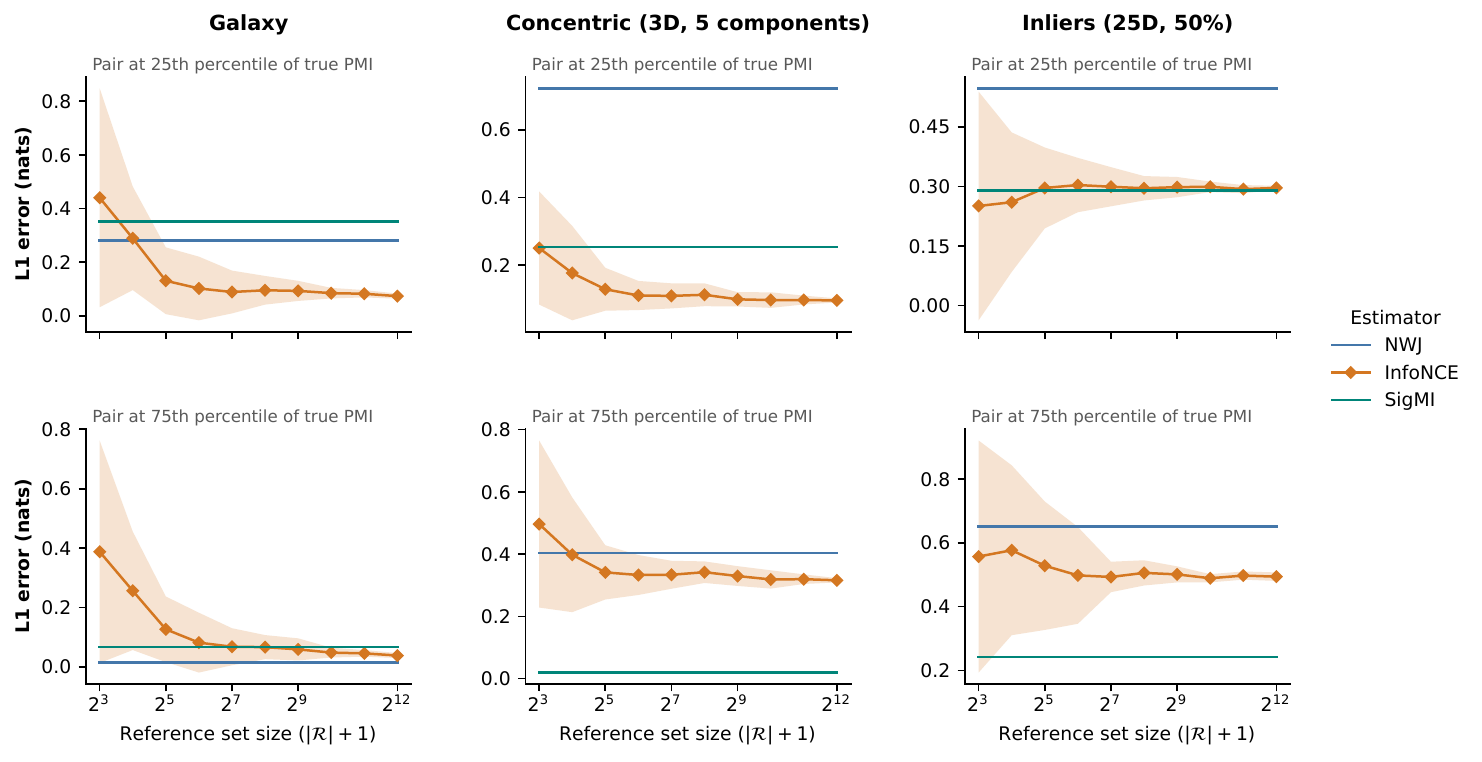}
\caption{\textbf{Reference set dependence of pairwise PMI $L_1$ error.} For
each task, we show fixed evaluation pairs at the 25th and 75th percentiles of
ground-truth PMI. Curves indicate mean $L_1$ error and its standard deviation
over 10 reference sets. InfoNCE's estimates show strong variance for small
reference sets, while SigMI and NWJ give one reference-independent estimate per
pair.}
\label{fig:pmi_reference_sets}
\end{figure}

Compared to InfoNCE, SigMIs have the favorable property that their estimates are
independent of any reference set. To illustrate this, we draw an independent
reference pool of 10,000 samples and report InfoNCE's estimates with respect to
reference pool subsets of varying sizes. Each sample of the test
set is scored by normalizing with 10 random reference subsets of sizes $|\mathcal
R|\in\{7,15,31,63,127,255,511,1023,2047,4095\}$.
\Cref{fig:pmi_reference_sets} shows six samples from three representative tasks.

\subsection{Registration datasets}
\label{app:datasets}

Learn2Reg 2025 \emph{LuMIR}
\citep{chen2026lumir,dufumier2022openbhb,taha2023magnetic,marcus2007open} is a
brain MRI dataset that consists of 27 locally evaluable pairs formed from 38
distinct volumes, split into 9 T1 to T1 pairs, 9 high-field T1 to high-field T1
pairs, and 9 T1 to T2 pairs. We split each category into 3 validation and
6 test samples, totaling 9 validation and 18 test set samples. One underlying
volume can be part of 2 pairs. We pick our splits to minimize the number of
volumes appearing in both validation and test sets, which results in one volume
shared each for the T1 categories, and zero volumes shared for the multimodal
category.
All volumes have a voxel size of $[1.0, 1.0, 1.0]$ mm and dimensions $[160, 224, 192]$.
The data is skull-stripped and underwent affine alignment. LuMIR does not provide region-of-interest masks.
Its public annotations comprise segmentation maps of 10 anatomical classes.
We follow the challenge's evaluation protocol and report mean Dice score.

Learn2Reg 2021 \emph{Abdomen} \citep{hering2022learn2reg} consists of 8 publicly
available T1 MRI to CT pairs. We split them into a validation set of 4 pairs and
a test set of 4 pairs. All volumes have voxel sizes of $[2.0, 2.0, 2.0]$ mm and
dimensions $[192, 160, 192]$.
The volumes underwent group-wise affine alignment. We perform unmasked
registration with no dataset-specific preprocessing.
The dataset provides segmentation maps for liver, spleen, and left and right
kidneys. We follow the official evaluation protocol and report mean Dice score.

The \emph{RESECT} brain dataset \citep{xiao2017resect} offers FLAIR MRI to
intra-operative, pre-resection US pairs from 22 low-grade-glioma patients. We use 8 pairs for
the validation set and 14 pairs for the test set. Native voxel spacing and
volume dimensions vary across subjects and modalities: FLAIR MRI has mean voxel
spacing $[1.000, 1.002, 1.002]$ mm and mean dimensions $[192.7, 251.6, 253.1]$,
whereas US has mean voxel spacing $[0.214, 0.214, 0.214]$ mm and mean dimensions
$[336.7, 365.0, 336.1]$ voxels.
The pairs come with rigid alignment from a neuro-navigation system. We resample
the ultrasound to the MRI image grid and perform masked registration with
ultrasound masks generated by thresholding the ultrasound and performing
$6\times6\times6$ average pooling.
RESECT provides 15-16 expert-annotated landmarks per pair, 338 in total. We
follow the CuRIOUS 2018 challenge's evaluation protocol \citep{xiao2020curious}
and report mean TRE in millimeters.

\emph{TRUSTED} \citep{ndzimbong2025trusted} is a public kidney registration
benchmark consisting of 59 CT and ultrasound pairs collected from 39 patients.
We use its first provided fold to keep patients split between test and
validation set and invert it, resulting in 12 validation and 47 test samples.
Native voxel spacing and volume dimensions vary across subjects and modalities:
CT has mean voxel spacing $[0.822, 0.822, 1.049]$ mm and mean dimensions
$[512.0, 512.0, 599.8]$, whereas US has mean voxel spacing $[0.300, 0.300,
0.300]$ mm and mean dimensions $[1024.0, 768.0, 739.7]$ voxels.
We apply the provided initial similarity transform estimated from landmarks 3 to
5, without added landmark noise. We remove embedded US preview frames and
graphics, then resample CT and US onto a shared grid with voxel spacing
$[2.0, 2.0, 2.0]$ mm, yielding mean dimensions of $[211.4, 211.4, 294.8]$
voxels. Similar to RESECT, we perform masked registration with US masks derived
from nonzero intensities by $6\times6\times6$ average pooling.
TRUSTED provides kidney segmentations and 7 expert-annotated landmarks per
kidney, although \citet{ndzimbong2025trusted} state there is only a single
reliably identifiable landmark. We therefore use a segmentation-based Dice score
as our metric, which we compute based on voxels.

\subsection{Registration solvers}
\label{app:reg_algorithms}

\emph{MultiresSVF} is LoCoR's \citep{honkamaa2025locor} implementation of a
multi-resolution, diffeomorphic registration pipeline based on scaling and
squaring \citep{arsigny2006scalingsquaring}.
Its gradient-based optimization works with all differentiable image
similarities. We fix its resolution schedule and regularizer type per dataset
and search parameters regarding optimization and regularization for each
dataset-similarity combination.
For LuMIR and Abdomen datasets we use \citeposs{honkamaa2025locor} released
default resolution schedule and bending-energy regularizer. For RESECT and
TRUSTED, we use the resolution schedule of their ReMIND2Reg 2025 submission with
diffusion regularization. Since TRUSTED comes with reliable rigid and isotropically
scaled alignment, we disable the included initial rigid stage in this case. For all
dataset-similarity combinations, if applicable, we search Adam's learning rate for
the initial affine or rigid stage within $[10^{-3}, 10^{-1}]$ in log space, the
learning rate for all deformable stages within $[10^{-3}, 10^{-1}]$ in log
space, and a multiplier for each stage's regularization weight in $[10^{-1},
10^{4}]$ in log space.

\emph{ConvexAdam} \citep{siebert2024convexadam} creates an initial deformation
field based on an offset-cost volume and convex optimization, followed by
further gradient-based optimization. The cost volume assigns matching costs for
a set of candidate offsets at regular spatial locations.
Therefore, similarity measures must be locally applicable and differentiable. In
the convex stage, we construct offset costs for image-based similarity measures
(Squared LNCC, Mattes MI, NMI, SRWCR, SigMI) by defining a cubic, local window
centered on each voxel, tracing which original resolution image voxels influence
each candidate cost in ConvexAdam's original representation-based
implementation, and computing a scalar matching cost for the union of all local
windows centered on these voxels. We found this approach to yield the best
results for heuristic experiments across similarities and datasets during
development. For ConvexAdam, we fix the convex stage's spatial parameters and
its smoothing schedule per dataset and search the Adam stage's learning rate and
regularization weight for each dataset-similarity combination.
We set the fixed parameters for LuMIR equal to the challenge's official
ConvexAdam baseline \citep{chen2026lumir}. For Abdomen, we follow
\citeposs{siebert2024convexadam} parameters for the same dataset but approximate
their Gaussian deformation smoothing with two passes of the released
implementation's $3\times3\times3$ average pooling. For RESECT, we use their
convex stage parameters for the CuRIOUS challenge, whose publicly released data
is the RESECT dataset. We use a grid spacing of 5 voxels and displacement
half-width of 6 voxels. For TRUSTED, whose voxels are about twice as large as
RESECT's, we use 2 and 3 voxels, respectively. Inspired by
\citeposs{juvekar2024remind} ReMIND2Reg 2025 ConvexAdam baseline, we disable the
Adam stage for both datasets. If applicable, the Adam stage's regularization
weight is searched in $[10^{-2}, 10^{2}]$ in log space and the Adam stage's
learning rate in $[10^{-2}, 10^{2}]$ in log space.

\emph{FireANTs SyN} \citep{jena2026fireants} is a multi-resolution,
diffeomorphic algorithm based on adaptive Riemannian optimization. Similar to
the widely used ANTs SyN \citep{avants2008antssynlocalncc,tustison2020antsx}
algorithm, it computes image similarities in a midpoint space and optimizes
transformations for both images.
Its Python-based implementation allows for arbitrary differentiable image
similarities. We fix the resolution schedule per dataset and perform
hyperparameter optimization for its Adam learning rate and the standard
deviations for Gaussian gradient and warp smoothing per dataset-similarity
combination.
We heuristically tune the resolution schedule for all datasets, search the
Adam learning rate in $[10^{-2}, 10^{1}]$ in log space, the gradient smoothing
standard deviation in $[0,5]$, and the warp smoothing standard deviation in $[0,
2.5]$.
Because FireANTs SyN optimizes two transformations, its memory requirements are
high. For the RESECT and TRUSTED datasets, we set stride $s = 2$ for SigMIs.

We perform all hyperparameter optimization over the validation sets using the
HEBO Bayesian optimizer \citep{cowen2022hebo} with a budget of 20 trials per
dataset-algorithm-similarity combination.

\subsection{Similarity measures}
\label{app:similarities}

\emph{Squared LNCC} \citep{avants2008antssynlocalncc} computes the mean squared,
normalized cross-correlation over local windows. It gives high similarity for
negative correlations, allowing it to handle multimodal settings. For
gradient-based registration, we use MONAI's \citep{cardoso2022monai}
implementation with default parameters. To construct ConvexAdam's cost volume,
we set the local window size to 17 voxels.

\emph{Mattes MI}
\citep{mattes2001mi} is a histogram-based implementation of mutual information
that replaces \citeposs{viola1997alignment} Gaussian Parzen kernels with B-splines.
We use the MONAI implementation with default parameters. To compute
the ConvexAdam cost volume efficiently, we implement a custom CUDA kernel
that processes local windows in parallel. We pick a local window size of 17.

\emph{NMI} \citep{studholme1999nmi} is a variation of mutual information that
normalizes with respect to the joint entropy. That makes it less sensitive to
the shared spatial overlap of two images. As for Mattes MI, we use MONAI with
default parameters for the gradient-based settings and our custom CUDA kernel
for parallel cost volume construction. The cost volume uses window size 17.

\emph{SRWCR} \citep{gong2019swrcr} implements a local correlation ratio
using a spatially weighted histogram, causing voxels closer to the window
center to contribute more.
We use \citeposs{honkamaa2025locor} baseline implementation with default
parameters for gradient-based registration, and a custom implementation
for ConvexAdam cost volume construction. We set its cost volume window size to 16.

\emph{MIND-SSC}
\citep{heinrich2013ssc} is a successor of the widely used MIND
\citep{heinrich2012mind} self-similarity descriptor. It replaces the intensity
image with voxel-wise descriptors, whose mean squared errors then form a strong
similarity measure. We use \citeposs{siebert2024convexadam} implementation with
default parameters.

\emph{Anatomix} \citep{dey2025anatomix} learns modality-independent
representations using a U-Net~\citep{ronneberger2015unet} with a multi-positive
supervised contrastive objective \citep{khosla2020supervised} using
domain-randomized, synthetic data. We use the released weights and follow its
released implementation, omitting the concatenation with MIND-SSC features for
the ConvexAdam cost volume construction to isolate its performance.

\subsection{Full registration methods}
\label{app:full_reg}

\emph{multiGradICON} \citep{demir2024multigradicon} is a foundation registration
model trained on multiple datasets spanning multiple anatomies. We apply its
instance-wise finetuning with default parameters and tune with respect to its
$\mathrm{lncc}^2$ similarity because squared LNCC performed the best overall of
all similarities implemented by multiGradICON in our LuMIR and RESECT
experiments in \cref{sec:exp_metrics}. Since the RESECT ultrasound images'
spatial support differs drastically from MRI, we adapt multiGradICON's
finetuning protocol to evaluate similarities only within the intersection of
fixed and moving image masks. Even though multiGradICON was only trained on MRI
and CT modalities, we report its performance on RESECT for completeness.

\emph{ANTs SyN} \citep{tustison2020antsx,avants2008antssynlocalncc} is a widely
used registration approach based on symmetric image normalization. It optimizes
transformations for both images, computing similarities on midpoint images. We
use its Mattes MI \citep{mattes2001mi} implementation. Similar to LoCoR's
registration algorithm, it requires configuring stages and setting registration
hyperparameters. For LuMIR, we rely on \citeposs{honkamaa2025locor} ANTs
baseline stage configuration, for RESECT we use the same stage settings as for our
FireANTs SyN solver in \cref{sec:exp_metrics}.

\emph{SynthMorph} \citep{hoffmann2022synthmorph} is a variant of VoxelMorph
\citep{balakrishnan2019voxelmorph} trained on synthetic data consisting of
domain-randomized random shapes. Because SynthMorph does not support masked
registration, we don't supply RESECT's masks.

\emph{LoCoR} \citep{honkamaa2025locor}, similarly to SRWCR
\citep{gong2019swrcr}, is a multimodal similarity measure that approximates a
local correlation ratio. It is packaged with the multi-resolution, diffeomorphic
registration pipeline we employed for our measure comparison in
\cref{sec:exp_metrics} (MultiresSVF), and optimizes basis functions per image
pair jointly with the image transformation. The pipeline requires specifying
stage configurations and registration hyperparameters. Similar to
\cref{sec:exp_metrics}, we use their default released stage configuration for
LuMIR and the stage configuration of their submission to the ReMIND2Reg 2025
challenge \citep{juvekar2024remind}.

For ANTs SyN, SynthMorph, and LoCoR, we perform \citeposs{honkamaa2025locor}
hyperparameter optimization protocol based on the HEBO Bayesian optimizer
\citep{cowen2022hebo}. Over each validation set, parameters are searched for 50
sampler trials plus 3 repeated runs with different random seeds for the top 3
Gaussian process model candidates.

\subsection{Field-of-view masking ablation}
\label{app:masking_ablation}

\paragraph{Setup.}
If one modality covers less anatomy than the other, patch
pairs at the field-of-view border contain partial signal in one patch. Without
masking, our training does not cover this scenario, and we
hypothesize that SigMI then scores such pairs unreliably. Independent masks per
patch (\cref{app:data-pipeline}) create these pairs during training (in addition to eliminating trivial separability of joint vs.\ product of marginals samples). We retrain
SigMI-R9, SigMI-R17, and SigMI-R33 without masking
and register with MultiresSVF using hyperparameters tuned as in
\cref{sec:exp_metrics} to test our assumptions.

\begin{table}[t]
  \caption{\textbf{SigMI with and without field-of-view masking.} MultiresSVF test set mean (standard deviation); $p$ is the masking probability. The better of each pair is shown in bold. $^{*}$: significantly better than counterpart (test of \cref{tab:solver-measure-comparison} with Holm correction over receptive fields).}
  \label{tab:masking-ablation}
  \centering
  \setlength{\tabcolsep}{3pt}
  \begin{tabular*}{\linewidth}{@{\extracolsep{\fill}}llcccc@{}}
    \toprule
    & & LuMIR & Abdomen & RESECT & TRUSTED \\
    \cmidrule(lr){3-3}
    \cmidrule(lr){4-4}
    \cmidrule(lr){5-5}
    \cmidrule(lr){6-6}
    Model & Masking & Dice (\%) $\uparrow$ & Dice (\%) $\uparrow$ & TRE (mm) $\downarrow$ & Dice (\%) $\uparrow$ \\
    \midrule
    \multirow{2}{*}{SigMI-R9} & $p=0$ & $\mathbf{88.22}~(2.38)$ & $75.89~(13.25)$ & $3.80~(6.58)$ & $90.70~(3.11)$ \\
     & $p=0.7$ & $88.19~(2.43)$ & $\mathbf{75.93}~(14.79)$ & $\mathbf{3.64}~(4.41)$ & $\mathbf{90.79}~(2.37)$ \\
    \midrule
    \multirow{2}{*}{SigMI-R17} & $p=0$ & $87.54~(2.62)$ & $84.79~(5.31)$ & $3.85~(4.60)$ & $89.13~(2.66)$ \\
     & $p=0.7$ & $\mathbf{87.80}^{*}~(2.37)$ & $\mathbf{85.49}~(4.03)$ & $\mathbf{3.22}^{*}~(4.24)$ & $\mathbf{89.32}~(2.59)$ \\
    \midrule
    \multirow{2}{*}{SigMI-R33} & $p=0$ & $\mathbf{85.84}~(3.04)$ & $76.59~(7.85)$ & $8.75~(6.40)$ & $87.54~(2.96)$ \\
     & $p=0.7$ & $85.82~(2.79)$ & $\mathbf{87.65}^{*}~(1.73)$ & $\mathbf{4.21}^{*}~(3.57)$ & $\mathbf{87.93}^{*}~(3.03)$ \\
    \bottomrule
  \end{tabular*}
\end{table}

\paragraph{Results.}
\Cref{tab:masking-ablation} shows the results. At R9, where fewer patches fall on a border, masking neither significantly improves nor hurts any of the four datasets, changing them by at most 0.09 Dice points and 0.16\,mm. At R17, it significantly improves two datasets and hurts none: LuMIR by 0.26 Dice points and RESECT by 0.63\,mm. At R33, it significantly improves three datasets and also hurts none: Abdomen by 11.06 Dice points, RESECT by 4.54\,mm, and TRUSTED by 0.39 Dice points. LuMIR, where both modalities cover the same anatomy, changes by 0.02 Dice points.

\end{document}